%% file: main.tex
\documentclass[10pt,twocolumn,letterpaper]{article}

\usepackage[pagenumbers]{cvpr}

\input{preamble}

\definecolor{cvprblue}{rgb}{0.21,0.49,0.74}
\usepackage[pagebackref,breaklinks,colorlinks,allcolors=cvprblue]{hyperref}

\def\confName{CVPR}
\def\confYear{2027}

\title{Exploring Geometric Pretraining for X-ray Prohibited Item Detection
}

\author{Yaqi Cai$^1$, Mingxuan Liu$^1$,  Elisa Ricci$^{1,2}$, Feng Xue$^{1}$\thanks{corresponding author}~~, Lorenzo Vaquero$^2$ \\
  $^1$University of Trento, $^2$Fondazione Bruno Kessler\\%
  }

\begin{document}
\maketitle

\input{sec/0_Abstract_v2}    
\input{sec/1_Introduction_v3}
\input{sec/2_Related_work}
\input{sec/3_Method_v2}
\input{sec/5_Experiments}
\input{sec/6_Conclusion}

\input{sec/X_suppl}
\twocolumn
\clearpage
{
    \small
    \bibliographystyle{ieeenat_fullname}
    \bibliography{main}
}
\end{document}

%% file: preamble.tex
\usepackage{booktabs}
\usepackage{multirow}
\usepackage{xcolor}
\usepackage{graphicx}
\usepackage{amsmath,amssymb}
\usepackage{bm}
\usepackage{xspace}
\usepackage{microtype}
\usepackage{tikz}
\usetikzlibrary{positioning,calc,arrows.meta}
\newcommand{\method}{GeoRay\xspace}
\usepackage{adjustbox}
\usepackage{bbm}
\usepackage{colortbl}
\definecolor{singlebg}{gray}{0.92}

\newcommand{\lingbot}{LingBot\xspace}

\newif\ifstubs
\stubsfalse
\newif\ifopix
\opixfalse

%% file: sec/0_Abstract_v2.tex
\begin{abstract}
Large-scale visual pretraining has transformed visual perception,
but its benefits for X-ray prohibited item detection (PID) are constrained due to distinct imaging characteristics and limited annotated data.
Unlike natural RGB images, X-ray scans alter surface appearance while retaining informative object geometry.
This motivates us to explore whether geometric pretraining can bridge the modality gap and enable scalable X-ray PID.
Through a systematic comparison of four foundation backbones,
we find that 2D geometry-oriented pretraining yields the strongest structural representations and the most precise object localization.
Moreover, it consistently shows stronger cross-dataset structural correspondence.
Building on these findings, we introduce GeoRay, a simple yet effective framework that reaches SOTA across many datasets.
GeoRay adapts pretrained structural priors to X-ray images through self-supervised learning and further enhances them via lightweight edge-guided feature re-injection.
Extensive experiments show that GeoRay further improves the frozen structurally pretrained backbone and widens its lead over other foundation-model detectors in mixed-dataset training.
Our findings highlight geometric pretraining as a promising foundation for scalable X-ray detection and establish GeoRay as a strong reference baseline.
Furthermore, GeoRay can serve as an effective localization tool for GPT-6 Astra.
Code is available at \href{https://github.com/yaqicai/GeoRay}{https://github.com/yaqicai/GeoRay.}
\end{abstract}

%% file: sec/1_Introduction_v3.tex
\section{Introduction}
\label{sec:intro}

\begin{figure}[t]
  \centering
  \includegraphics[width=0.475\textwidth]{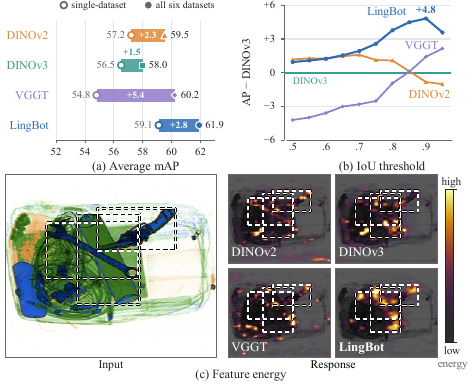}
  \caption{Performance comparison of four pretrained backbones~\cite{dinov2,dinov3,vggt,lingbotvision2026} when trained on single datasets and on a mixture of six datasets. LingBot outperforms the other backbones in average mAP, especially at strict IoU thresholds. The feature energy further shows that LingBot's frozen features concentrate on object extents.
  }
  \label{fig:overview}
\end{figure}

X-ray prohibited item detection (PID) aims to localize and recognize threats in luggage and parcels, supporting security screening in airports, logistics hubs, exhibitions, and public facilities~\cite{akcay2022survey,sixray,pidray}.
In recent years, progress in X-ray PID has remained constrained by the limited category coverage and imaging diversity of available datasets, as acquiring and annotating scans requires specialized equipment and expertise.
Yet, over the same period, other visual tasks such as autonomous driving~\cite{yang2024vidar}, dense prediction~\cite{yang2024depthanything,depthart2026}, anomaly detection~\cite{Li2026MuScV2} and object detection~\cite{liu2024groundingdino} have advanced through large-scale pretraining and diverse data.
This contrast raises a question:
\textit{{``Can X-ray PID simply follow the same path, benefiting from large-scale visual pretraining and heterogeneous datasets?''}}

Realizing these benefits, however, is not straightforward.
Existing X-ray detectors commonly rely on RGB-pretrained backbones~\cite{hixray,pidray,aodetr}, yet the two modalities encode different visual information.
X-ray images encode material-dependent attenuation, \textit{discarding} surface textures and color cues while preserving informative object shapes, boundaries, and spatial structures~\cite{akcay2022survey,zhang2026pdsxray}.
This mismatch can limit the transfer of representations that rely heavily on such surface cues.
Inspired by the emphasis on geometry and spatial relationships in robotic perception, we turn our attention to geometry-oriented models such as VGGT~\cite{vggt} and LingBot~\cite{lingbotvision2026}.
Their focus on structural cues aligns with the information preserved in X-ray images. 
We therefore hypothesize that \textit{geometry-oriented pretraining may transfer more effectively to X-ray PID than semantics-focused pretraining}.

To investigate this,
we systematically compare four foundation backbones with distinct learning objectives in~\cref{fig:overview}:
DINOv2~\cite{dinov2}, DINOv3~\cite{dinov3}, VGGT~\cite{vggt}, and LingBot~\cite{lingbotvision2026}.
While the DINO series performs well,
VGGT performs worst in single-dataset training, whereas LingBot consistently leads,
particularly at strict IoU thresholds.
Further analysis shows that LingBot's frozen features better capture object extents and boundaries,
highlighting the particular value of 2D structural priors for X-ray localization.

This leads to a further question:
can structural priors provide a better representation for X-ray cross-dataset learning?
The key challenge lies in the substantial appearance variation caused by the differences in \textit{scanners}, \textit{pseudo-color mappings}, and \textit{imaging conditions}.
We integrate six different X-ray datasets~\cite{clcxray,dvxray,sixray,hixray,pidray,pixray} for mixed training,
and show that mixed training benefits all evaluated backbones,
with LingBot consistently performing best.
LingBot also shows consistent structural responses to the same categories across datasets.
These findings suggest that 2D structural pretraining supports learning from heterogeneous X-ray data.

Building on these findings,
we introduce \textbf{\method},
a boundary-guided framework designed to better exploit pretrained structural priors for X-ray detection.
\method first adapts LingBot to X-ray imaging through self-supervised pretraining on unlabeled X-ray scans.
Then, since rich structural cues encoded in the backbone may not be fully utilized by detection supervision,
we introduce a simple yet effective design that extracts refined geometric cues from backbone features and feeds them back to enhance the backbone's structural representations.
Extensive experiments show that LingBot already provides a strong foundation for X-ray detection.
GeoRay further improves single-dataset performance and widens its lead over other foundation-model detectors in mixed-dataset training.
Our contributions can be summarized as follows:
\begin{itemize}
\item Through systematic investigation, we reveal that large-scale, geometry-centric pretrained backbones can benefit X-ray detection, paving the way for scaling trends similar to those observed in RGB vision.
\item Inspired by these findings, we introduce GeoRay, which adapts and strengthens pretrained structural representations through X-ray self-supervision and edge-guided structural re-injection.
\item Extensive experiments across six heterogeneous X-ray datasets establish GeoRay as a strong reference baseline, achieving leading performance in both single- and mixed-dataset detection.
\item Giving GPT-6 Astra access to the GeoRay API,
we boost Astra's mAP from 29.6 to 68.8 across six datasets,
demonstrating GeoRay's effectiveness as a localization tool.

\end{itemize}

%% file: sec/2_Related_work.tex
\section{Related Work}
\label{sec:related_work}
\begin{figure*}[t]
\centering
\includegraphics[width=\textwidth]{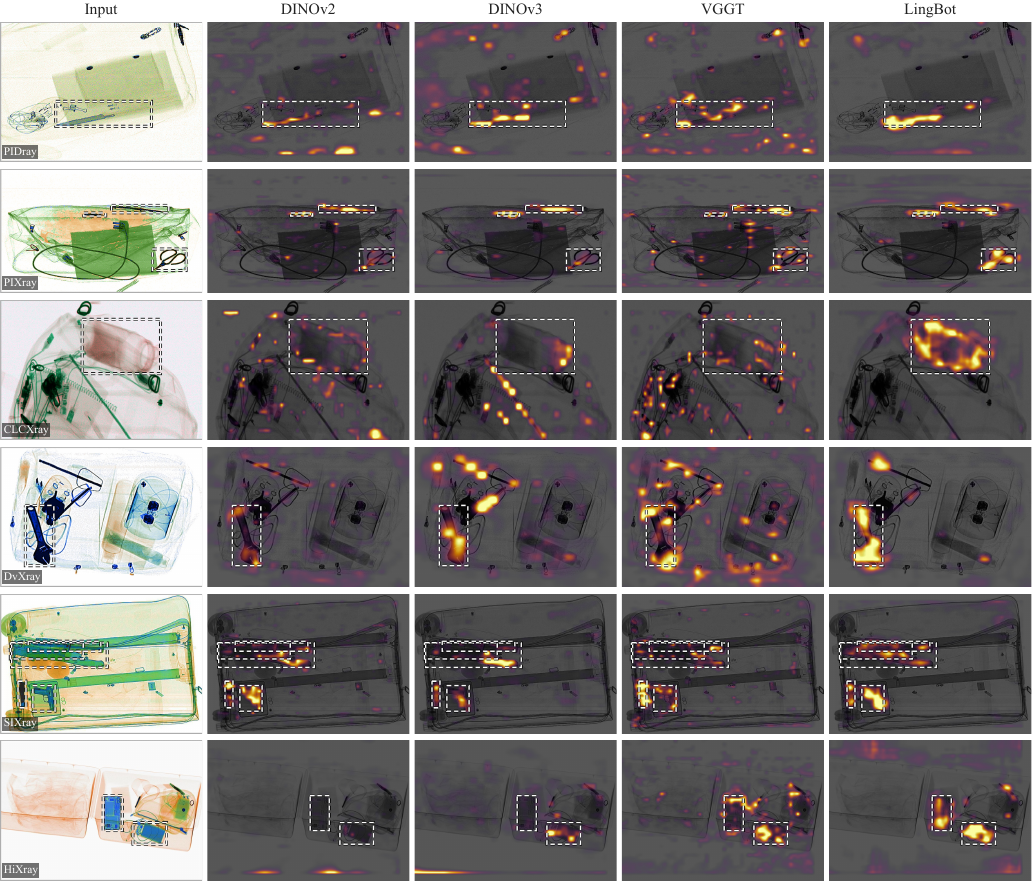}
\caption{%
Comparison of feature energy of four frozen backbones across X-ray datasets.
Compared with other backbones, LingBot produces more localized and boundary-aligned responses across scanners.}
\label{fig:tokens}
\end{figure*}

\noindent\textbf{X-ray prohibited item detection.}
Conventional X-ray prohibited item detection methods tackle the challenges of X-ray imaging through design at the representation and detection levels~\cite{hixray,pidray,opixray,clcxray,aodetr}.
For example, LIM~\cite{hixray} introduces a lateral inhibition module to suppress interference from overlapping objects, while AO-DETR~\cite{aodetr} designs anti-overlapping queries to separate overlapping items during detection.
Nevertheless, these methods are trained on single dataset, which limited by the scarcity of annotation and narrow category coverage.
Thus, DML-Net~\cite{dmlnet} introduces dataset-specific distillation to learn from multiple datasets and cover more categories.
Despite these advances, most methods still build on backbones pretrained for semantic understanding on RGB images, whose semantics differ substantially from those of X-ray images due to superposition and sparse texture~\cite{akcay2022survey,zhang2026pdsxray}.
Existing studies further show that stronger pretrained backbones improve X-ray prohibited item detection~\cite{akcay2022survey,cani2026comparative}.
However, backbones pretrained for other purposes, such as 2D structure and 3D spatial priors, remain unexplored for X-ray detection, although their geometric representations could benefit the precise localization of prohibited items.

\vspace{3pt}
\noindent\textbf{Vision foundation models} have evolved from supervised recognition to general-purpose visual representation learning.
Large-scale pretraining methods, such as CLIP~\cite{radford2021clip} and MAE~\cite{he2022mae}, laid the groundwork for transferable representations,
while DINOv2~\cite{dinov2} and DINOv3~\cite{dinov3} further advanced self-supervised learning and dense visual features.
More recently, geometric pretraining has extended these capabilities toward spatial perception,
with VGGT~\cite{vggt} learning explicit 3D correspondence and LingBot~\cite{lingbotvision2026} emphasizing 2D boundaries and structure.
Together, these advances have expanded visual pretraining from semantic understanding to spatial and geometric perception.
In this paper, we select DINOv2, DINOv3, VGGT, and LingBot for investigation to cover three representative pretraining paradigms: semantic invariance, 3D geometry, and 2D structural geometry.

\vspace{3pt}
\noindent\textbf{Frontier models as tool orchestrators.}
Frontier models have attracted growing attention for their ability to complete diverse tasks by calling external tools and combining the results with their own visual understanding and reasoning~\cite{gpt6astra}.
A recent study evaluates one such model, GPT-6 Astra, across a broad range of computer vision tasks~\cite{astra_vision}.
It finds that Astra performs surprisingly well on semantic and reasoning tasks, including object detection on natural images, yet falls short when outputs must be metrically precise or rely on specialized knowledge.
X-ray prohibited item detection exposes both weaknesses, as it requires precise boxes on images that differ markedly from natural images.
We therefore evaluate Astra on this task, both alone and with a specialist detector it can query as a tool, and show that \method serves as an effective localization tool for it.

%% file: sec/3_Method_v2.tex
\section{Method}
\label{sec:study_of_backbone}

To explore pretrained backbones for X-ray prohibited item detection, we compare four representative models on six datasets within a unified category space, where the 2D structural backbone shows strength in capturing the extent of objects.
After the investigation, one can in principle apply any detection strategy to the 2D structural backbone, for which we further explore efficient semantic adaptation and explicit boundary supervision.

\begin{table}[t]
    \centering
    \caption{%
    Analysis of frozen backbone representations using linear probes and token similarities with average over six X-ray datasets.}
    \label{tab:structure}
    \small
    \renewcommand{\arraystretch}{0.9}
    \setlength{\tabcolsep}{6pt}
    \begin{adjustbox}{width=1\linewidth}
      \input{sec/tables/tab_structure}
    \end{adjustbox}
\end{table}

\subsection{Exploring Pretrained Backbones in X-ray PID}
\label{subsec:preliminary_study}
We explore four pretrained backbones as frozen encoders within a common detection framework.
We use \textbf{semantic-oriented} DINOv2~\cite{dinov2}, which combines image-level self-distillation with masked patch prediction to learn global and local semantics, while DINOv3~\cite{dinov3} adds Gram anchoring to preserve dense feature consistency.
For explicit 3D geometry, VGGT~\cite{vggt} jointly predicts \textbf{cross-view correspondence} such as camera parameters, depth maps and point maps.
For 2D spatial structure, \lingbot~\cite{lingbotvision2026} incorporates \textbf{masked boundary modeling} into self-distillation.
We evaluate these representations under both single- and mixed-dataset training, and the common setup is detailed in \cref{subsec:framework}.

\noindent\textbf{Boundary-oriented pretraining supports precise localization.} 
Geometrically pretrained models exhibit more precise box prediction than other backbones in X-ray detection, where \lingbot achieves the highest average mAP among the four frozen backbones under both training settings.
As shown in~\cref{fig:overview,tab:structure}, the geometric pretrained backbones, VGGT and \lingbot, outperform the DINO series at strict IoU thresholds, suggesting more accurate recovery of object extents.
The oracle analysis further supports this localization advantage, since \lingbot achieves the highest mAP with oracle class labels, whereas DINOv2 performs best with oracle boxes.
\textit{Hence, we argue that boundary-oriented backbones which embed boundary and extent priors are stronger feature encoders for X-ray prohibited item detection.}

\noindent\textbf{Boundary modeling in geometric pretraining which encodes object extents and boundaries can transfer to X-ray images.}
Frozen representations learned through 2D structural pretraining perform best on object-extent and boundary probes.
Though detection metrics help identify suitable pretrained backbones, they do not explain why geometrically pretrained representations produce more accurate and tighter bounding boxes.
We therefore further analyze the spatial information encoded in these representations and its relationship to object localization.
As shown in~\cref{tab:structure}b--c, \lingbot, whose pretraining incorporates masked boundary modeling, encodes object regions and outlines that can be recovered through object-token matching and boundary queries.
The feature-energy visualizations in~\cref{fig:tokens} also show more localized responses around objects, complementing the quantitative evidence that its features capture object extents and boundaries.
\textit{This observation reveals that boundary modeling goes beyond RGB geometric priors and instead serves as a fundamental visual cue for learning spatially structured representations in X-ray PID.}

\begin{figure*}[t]
  \centering
  \includegraphics[width=\textwidth]{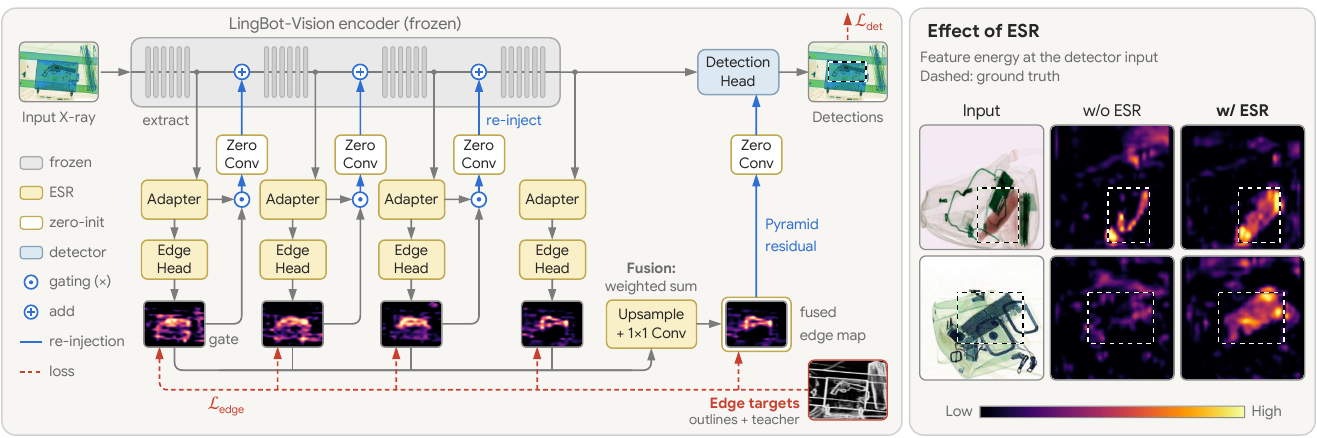}
  \caption{Overview of the proposed edge-guided structural re-injection in \method. ESR combines mask-outline and pseudo-edge supervision to progressively refine the pretrained representation through gated re-injection.}
  \label{fig:method}
\end{figure*}

\noindent\textbf{Structural representations remain consistent across datasets.}
The boundary-pretrained backbone, \ie, \lingbot, exhibits stronger cross-dataset correspondence, with more salient responses to same-class objects.
The transfer of 2D structural representations from RGB to X-ray images encourages us to investigate whether their structural information is also shared across X-ray datasets.
Since scanner-specific pseudo-color mappings change object appearance, cues from shape and boundaries offer a possible basis for correspondence across these domains.
Following~\cite{amir2021,dift}, we evaluate cross-dataset token similarities and their saliency; same-class objects yield corresponding responses across datasets, while \lingbot distinguishes their regions most clearly from the surrounding image content.
We then conduct mixed training on all six datasets to examine whether their complementary annotations can improve detection through a shared representation.
VGGT and \lingbot obtain larger average gains from mixed training than the DINO series, with \lingbot retaining the highest average mAP, as shown in~\cref{tab:single_vs_joint}.
Since \lingbot also responds most consistently to same-class objects across datasets, its structural priors provide a shared basis for learning from heterogeneous X-ray data.
\textit{Together, these results suggest that 2D structural representations support both precise localization and effective learning across heterogeneous X-ray datasets.}

\subsection{\method}
Building on these findings, we continue our study to better elicit and enhance these structural priors of \lingbot for X-ray PID.
Thus, we present \method, a framework that addresses the remaining modality gap while strengthening the object-extent and boundary cues identified in our study.
\method consists of two components: X-ray semantic adaptation (XSA), which adapts the pretrained representation to X-ray images, and edge-guided structural re-injection (ESR), which reinforces structural features through explicit edge supervision and gated re-injection.

\subsubsection{X-ray Semantic Adaptation}
\label{subsec:XSA}
We propose X-ray semantic adaptation (XSA) to align the pretrained backbone's semantic representations with X-ray images through self-supervised distillation, while aiming to preserve its geometric priors.

Given an unlabeled image pool $\mathcal{D}_u$ comprising scans from heterogeneous datasets, we initialize a student backbone $f_\theta$ and a teacher $f_\xi$ from pretrained \lingbot weights.
Following the DINOv2 training paradigm~\cite{dinov2}, we optimize the student through self-distillation, combining the cross-view DINO loss~\cite{dino}, masked-patch iBOT loss~\cite{ibot}, and KoLeo regularization~\cite{sablayrolles2019koleo}.
Specifically, the teacher processes global views, while the student processes both global and local views, with token masking applied to the student's global views.
Only the student receives gradients; the teacher provides stop-gradient targets, and its parameters are updated through an exponential moving average (EMA), $\xi\leftarrow m\xi+(1-m)\theta$, where $m$ is the momentum coefficient.

XSA aims to adapt semantic representations to X-ray images, whose appearance varies with scanner-specific pseudo-color mappings.
We therefore apply spatial augmentations, such as random cropping and flipping, while excluding operations that disrupt color patterns or boundary information, \eg, color jitter and blurring.
To reflect the multiplicative nature of X-ray transmission attenuation, we construct mixed views $v$ from two independently sampled scans $x_a,x_b\in\mathcal{D}_u$ as $v=\mathcal{A}(x_a)\odot\mathcal{A}(x_b)$, where $\mathcal{A}$ denotes the augmentation and $\odot$ denotes element-wise multiplication.

After XSA, we retain the EMA teacher weights as $\theta^*=\xi$ and freeze the resulting backbone for subsequent detector training.
The effects of XSA on semantic and geometric representations are evaluated in~\cref{subsec:components}.

\subsubsection{Edge-guided Structural Re-injection}
\label{subsce:ESR}
Building on the finding that 2D geometrically pretrained backbones better encode object extents and boundaries, we seek to make fuller use of these structural priors.
While partially occluded objects in RGB images can retain distinct visible boundaries, superimposed objects and their internal structures make boundaries more complex in X-ray images.
We therefore introduce edge-guided structural re-injection (ESR) to progressively extract and refine geometric representations with boundary supervision from an external teacher.

We extract edge features at multiple backbone depths and re-inject them using gates derived from the corresponding edge predictions.
At depth $k$, a lightweight convolutional adapter $A_k$ produces edge features $z_k=A_k(F_k)\in\mathbbm{R}^{h\times w\times c}$, where $F_k$ denotes the features from the frozen backbone.
A pointwise linear projection $w_k$ then predicts the corresponding edge-logit map, $e_k=w_k^\top z_k$.

\noindent\textbf{Backbone re-injection.}
ESR re-injects structural features into the token stream of the frozen backbone to reinforce geometric information in subsequent blocks.
The local edge predictions serve as spatial gates, emphasizing structural responses at likely object boundaries:
\begin{equation}
  \begin{aligned}
     r_k = \operatorname{flatten}(V_k(z_k\odot\sigma(e_k))),
  \end{aligned}
  \label{eq:inject}
\end{equation}
where $V_k$ is a convolution that projects the gated features to the channel dimension of $F_k$, and $\sigma$ is the sigmoid activation.
Letting $T_k$ denoting the backbone's token stream at depth $k$, the next block computes $T_{k+1}=\Phi_{k+1}(T_k+r_k)$, where $\Phi_{k+1}$ denotes the block transformation.
This progressive re-injection allows subsequent backbone blocks to refine their representations using explicit boundary cues while keeping the pretrained backbone weights fixed.

\noindent\textbf{Feature pyramid enhancement.}
Following boundary-aware dense prediction methods~\cite{gatedscnn,opixray}, we also use the side-branch edge features to enhance the detector's feature pyramid.
For each pyramid level $s$, learnable fusion weights $\alpha_s$ combine the four edge features:
\begin{equation}
    \bar z_s = \sum_{j=1}^{4}
      \operatorname{softmax}(\alpha_s)_j\,z_j.
  \label{eq:fusion}
\end{equation}
The enhanced pyramid feature is then
\begin{equation}
  \tilde P_s=P_s + U_s(\operatorname{resize}_s(\bar z_s\odot g)).
  \label{eq:pyramid}
\end{equation}
Here, $P_s$ denotes the original pyramid feature, $\operatorname{resize}_s$ matches its spatial resolution, and $U_s$ projects the gated edge features to its channel dimension.
The gate $g=\sigma(\operatorname{CONV}\{e_1,\ldots,e_4\})$ is obtained by convolutionally fusing the four edge-logit maps and applying a sigmoid.
Both $V_k$ and $U_s$ are zero-initialized, so the initial forward pass matches that of the same \lingbot-based detector without re-injection.

\noindent\textbf{Edge supervision.}
We use outlines from the mask annotations in PIDray and PIXray as edge supervision.
Since mask annotations are not widely available across X-ray datasets, we additionally use an off-the-shelf edge network~\cite{sauge} to provide soft pseudo-edge targets over all scans.
Together, XSA and ESR adapt the pretrained representation to X-ray images and turn its boundary cues into explicit guidance for detection.
By reinforcing these cues at multiple depths and pyramid levels, \method builds directly on the spatial structure identified in our study.

\begin{table}[t]
  \centering
  \caption{Statistics of six datasets, each from its own scanner.}
  \label{tab:datasets}
  \small
  \renewcommand{\arraystretch}{0.9}
  \setlength{\tabcolsep}{12pt}
  \resizebox{\linewidth}{!}{\input{sec/tables/tab_datasets}}
\end{table}

\begin{table}[t]
  \centering
  \caption{Comparison between single and mixed training on AP$^{95}_{50}$. GeoRay$^{\dagger}$ is initialized with XSA for both settings, and avg. AP$^{95}_{50}$ represents average on all six datasets.}
  \label{tab:single_vs_joint}
  \small
  \renewcommand{\arraystretch}{0.9}
  \setlength{\tabcolsep}{2pt}
  \resizebox{\linewidth}{!}{\input{sec/tables/tab_single_vs_joint_v4}}
\end{table}

%% file: sec/tables/tab_structure.tex
\begin{tabular}{@{}llcccc@{}}
\toprule
 & metric & DINOv2 & DINOv3 & VGGT & LingBot \\
\midrule
\multicolumn{6}{@{}l}{\emph{(a) Oracle vs single-dataset training}} \\
Vanilla & mAP & 57.2 & 56.5 & 54.8 & \textbf{59.1} \\
Class oracle & mAP & 58.9 & 58.4 & 57.4 & \textbf{61.0} \\
Box oracle & mAP & \textbf{80.8} & 79.3 & 74.1 & 79.5 \\
\midrule
\multicolumn{6}{@{}l}{\emph{(b) Localization}} \\
Box refinement & IoU & 0.690 & 0.690 & 0.685 & \textbf{0.702} \\
Object token & mask IoU & 0.399 & 0.427 & 0.364 & \textbf{0.431}  \\
\midrule
\multicolumn{6}{@{}l}{\emph{(c) Geometric embedding}} \\
Boundary query & AUROC & 0.897 & 0.902 & 0.909 & \textbf{0.931} \\
Object token at the edge & AUROC & 0.678 & 0.700 & 0.651 & \textbf{0.706}  \\
Attention on edge  & \% & 53.9 & 56.2 & 51.6 & \textbf{60.1} \\
\midrule
\multicolumn{6}{@{}l}{\emph{(d) Cross datasets similarity}} \\
Token similarity & AUROC & 0.862 & 0.857 & 0.696 & \textbf{0.875} \\
Similarity saliency & cosine & 0.289 & 0.295 & 0.143 & \textbf{0.441} \\
\bottomrule
\end{tabular}

%% file: sec/tables/tab_datasets.tex
\begin{tabular}{@{}lccccc@{}}
\toprule
Dataset & Class & Shared Class & Train & Val & Test \\
\midrule
CLCXray~\cite{clcxray} & 5 & 5 & 7,652 & 500 & 956 \\
DvXray~\cite{dvxray} & 14 & 14 & 6,724 & 500 & 1,500 \\
SIXray~\cite{sixray} & 5 & 5 & 6,996 & 500 & 1,412 \\
HiXray~\cite{hixray} & 6 & 3 & 34,163 & 500 & 9,069 \\
PIDray~\cite{pidray} & 12 & 10 & 28,954 & 500 & 18,220 \\
PIXray~\cite{pixray} & 14 & 14 & 3,532 & 500 & 757 \\
\midrule
Combination & 22 & 17 & 88,021 & 3,000 & 31,914 \\
\bottomrule
\end{tabular}

%% file: sec/tables/tab_single_vs_joint_v4.tex
\begin{tabular}{@{}llcccccc|c@{}}
\toprule
Model & Training & CLCXray & DvXray & SIXray & HiXray & PIDray & PIXray & Avg. AP$^{95}_{50}$ \\
\midrule
\rowcolor{singlebg}\cellcolor{white}DINOv2-L/14 & single & 54.2 & 52.8 & 59.4 & 43.2 & 62.4 & 71.2 & 57.2 \\
 & mixed & \underline{59.0} & 55.6 & 58.2 & 45.4 & 66.8 & 71.9 & 59.5 \\
 & {\color{teal}$\Delta$} & {\color{teal}+4.8} & {\color{teal}+2.8} & {\color{teal}-1.2} & {\color{teal}+2.2} & {\color{teal}+4.4} & {\color{teal}+0.7} & {\color{teal}+2.3} \\
\midrule
\rowcolor{singlebg}\cellcolor{white}DINOv3-L/16 & single & 54.9 & 50.3 & 58.4 & 42.8 & 63.3 & 69.1 & 56.5 \\
 & mixed & 57.0 & 54.3 & 55.9 & 44.3 & 64.9 & 71.7 & 58.0 \\
 & {\color{teal}$\Delta$} & {\color{teal}+2.1} & {\color{teal}+3.9} & {\color{teal}-2.4} & {\color{teal}+1.5} & {\color{teal}+1.6} & {\color{teal}+2.7} & {\color{teal}+1.6} \\
\midrule
\rowcolor{singlebg}\cellcolor{white}VGGT-1B & single & 52.9 & 49.4 & 54.1 & 43.5 & 58.4 & 70.2 & 54.8 \\
 & mixed & 57.7 & 60.7 & 55.4 & \underline{45.5} & 64.7 & 77.0 & 60.2 \\
 & {\color{teal}$\Delta$} & {\color{teal}+4.8} & {\color{teal}+11.4} & {\color{teal}+1.3} & {\color{teal}+1.9} & {\color{teal}+6.2} & {\color{teal}+6.8} & {\color{teal}+5.4} \\
\midrule
\rowcolor{singlebg}\cellcolor{white}LingBot-L/16 & single & \underline{56.2} & \underline{55.6} & \underline{59.9} & \underline{44.4} & \underline{64.4} & \underline{74.1} & \underline{59.1} \\
 & mixed & 58.4 & \underline{61.9} & \underline{59.6} & 45.3 & \underline{67.6} & \underline{78.7} & \underline{61.9} \\
 & {\color{teal}$\Delta$} & {\color{teal}+2.2} & {\color{teal}+6.3} & {\color{teal}-0.3} & {\color{teal}+0.9} & {\color{teal}+3.2} & {\color{teal}+4.7} & {\color{teal}+2.8} \\
\midrule
\rowcolor{singlebg}\cellcolor{white}GeoRay$^{\dagger}$ & single & \textbf{60.2} & \textbf{65.8} & \textbf{62.3} & \textbf{50.8} & \textbf{73.7} & \textbf{80.3} & \textbf{65.5} \\
 & mixed & \textbf{59.1} & \textbf{68.2} & \textbf{64.6} & \textbf{51.1} & \textbf{71.9} & \textbf{83.1} & \textbf{66.3} \\
 & {\color{teal}$\Delta$} & {\color{teal}-1.1} & {\color{teal}+2.3} & {\color{teal}+2.2} & {\color{teal}+0.2} & {\color{teal}-1.8} & {\color{teal}+2.8} & {\color{teal}+0.8} \\
\bottomrule
\end{tabular}

%% file: sec/5_Experiments.tex
\section{Experiments}
\label{sec:results}

In this section, based on the implementation details provided in~\cref{subsec:framework}, we first establish the effect of backbone choice under single-dataset and mixed supervision in~\cref{subsec:backbone_results} and compare detection performance of proposed \method with baselines for mixed training in~\cref{subsec:compare_baselines}, then use comparisons and ablations to examine the value of semantic adaptation and structural re-injection in~\cref{subsec:components}.
Finally, we further analyze the detection gains of the proposed \method through  object query visualization and tool calling by a frontier agentic orchestrator in~\cref{sec:object_query,sec:astra_main}.

\subsection{Implementation Details}
\label{subsec:exp_impl}
\label{subsec:framework}

\noindent\textbf{Evaluation protocol.}
We evaluate on CLCXray~\cite{clcxray}, DvXray~\cite{dvxray}, SIXray~\cite{sixray}, HiXray~\cite{hixray}, PIDray~\cite{pidray}, and PIXray~\cite{pixray}, using a unified space of 22 classes obtained by standardizing category names and merging semantically related labels across datasets, as shown in~\cref{tab:datasets}.
For example, \emph{Water} in HiXray and \emph{Plastic Bottle} in CLCXray are mapped to \emph{Liquid container}, and the full mapping and exclusions are provided in the supplementary material.
Single-dataset training uses detection labels from one dataset, whereas mixed training pools labels from all six.
We report mAP~\cite{coco} as the unweighted average over the test sets of the six datasets and select checkpoints on their held-out validation sets.

\begin{table}[t]
  \centering
  \caption{Detection results under mixed-dataset training with mAP on each dataset and averaged AP. LIM, SDANet, and AO-DETR are integrated into the frozen \lingbot detector. $^{*}$RT-DETR is trained end to end, and $\Delta$ denotes the gain over \lingbot.}
  \label{tab:main}
  \label{tab:refs}
  \Large
  \resizebox{\linewidth}{!}{\input{sec/tables/tab_main_refs}}
\end{table}
\begin{table}[t]
  \centering
  \caption{Ablation of the proposed XSA and ESR under mixed training on six X-ray datasets.}
  \label{tab:xsa_esr}
  \Large
  \resizebox{\linewidth}{!}{\input{sec/tables/tab_ablation_xsa_esr}}
\end{table}

\begin{figure*}[t]
  \centering
  \includegraphics[width=\textwidth]{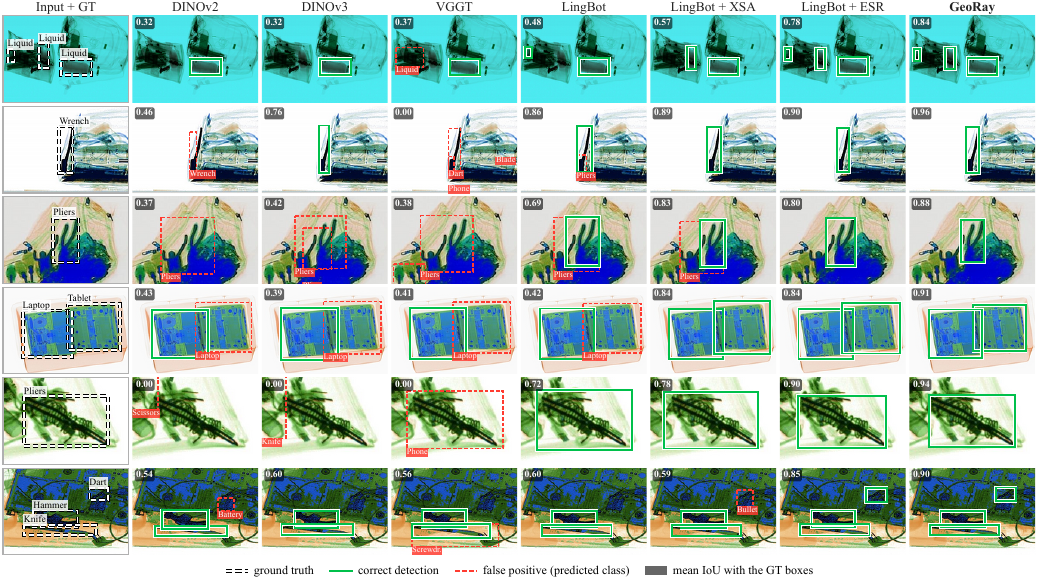}
  \caption{Detection comparisons across six datasets. Selected examples show improved localization from frozen backbones to \method. Dashed white boxes denote ground truth, and red boxes indicate false positives.}
  \label{fig:comparison}
\end{figure*}

\noindent\textbf{Setup.}
For a fair comparison, all foundation backbones use an RT-DETR-L detector~\cite{rtdetr} with a three-level pyramid read from the final backbone block.
Detectors are trained for 50k updates at $512^2$ resolution with a batch size of 64 and AdamW, using a learning rate of $3.85\times10^{-4}$, 1k warm-up updates, and linear decay.
XSA adapts \lingbot-L/16 on 93,759 unlabeled X-ray images for 30k updates, and the exported EMA teacher initializes both single-dataset and mixed-training detectors for \method.
Thus, these two settings differ in detection supervision while sharing semantically enhanced backbones.
During detector training, the adapted backbone is frozen and ESR is optimized with the detector, with gradients passing through backbone activations to earlier re-injection modules.
Further implementation details are provided in the supplementary material.

\subsection{Transfer of Pretrained Representations}
\label{subsec:backbone_results}

\noindent\textbf{Pretraining and supervision.}
Among the four frozen backbones, boundary-oriented pretraining yields the strongest results under both supervision settings, with \lingbot reaching 59.1 mAP in single-dataset training and 61.9 under mixed training in~\cref{tab:single_vs_joint}.
Mixed training improves every backbone's average, with VGGT gaining the most but remaining below \lingbot.
The different outcomes of these two geometrically pretrained backbones indicate that the form of the learned geometry matters.
\textit{Together with the probes in~\cref{subsec:preliminary_study}, this consistent lead suggests that representations preserving 2D structure benefit both X-ray localization and learning across heterogeneous datasets.}

\noindent\textbf{Gains from \method.}
\method improves frozen \lingbot on all six datasets under both supervision settings, gaining 4.4 mAP with mixed training and 6.4 with single-dataset training, as shown in~\cref{tab:main,tab:single_vs_joint}.
With the same XSA backbone, mixing detection labels adds a further 0.8 mAP on the shared evaluation images, although individual datasets do not all improve.
\textit{The substantial gains under single-dataset supervision demonstrate the effectiveness of \method, with mixed detection labels providing only a modest additional benefit.}

\noindent\textbf{Localization quality.}
As shown in~\cref{tab:main}, the improvement is particularly evident when accurate boxes are required, with \method gaining 6.0 AP$_{75}$ over frozen \lingbot, compared with 1.9 AP$_{50}$.
The selected detections in~\cref{fig:comparison} illustrate the same behavior, with boxes following object extents more closely under superposition, alongside fewer recognition errors.
These observations connect the detection gains to the structural cues studied in~\cref{subsec:preliminary_study}; additional examples are provided in the supplementary material.

\subsection{Comparison with X-ray Detection Baselines}
\label{subsec:compare_baselines}

\method outperforms the compared baselines under mixed training, exceeding SDANet and end-to-end RT-DETR-L by 3.6 and 3.2 mAP, respectively, as shown in~\cref{tab:main}.
LIM~\cite{hixray}, SDANet~\cite{pidray}, and AO-DETR~\cite{aodetr} are evaluated as modules integrated into the original frozen \lingbot detector under the same detection-training schedule and evaluation.
These results support adapting the representation before detection training and refining its features through structural re-injection while keeping the backbone frozen.

\begin{figure*}[t]
  \centering
  \includegraphics[width=\textwidth]{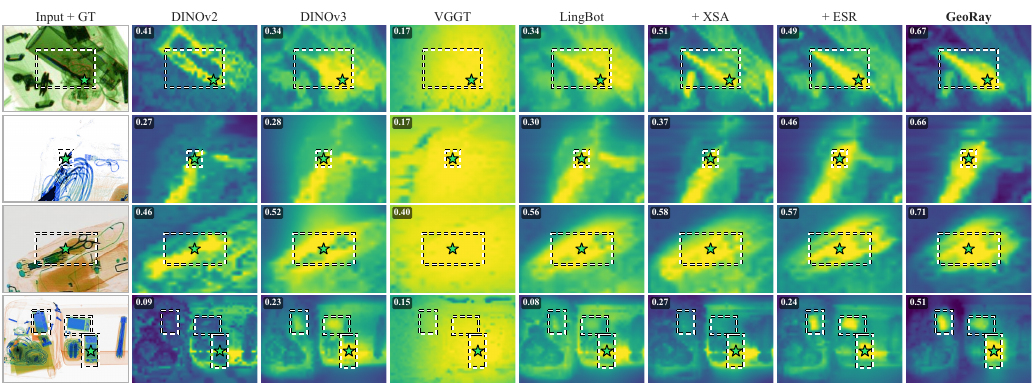}
  \caption{Object-query similarity maps, where stars mark queries and maps are independently normalized. Scores and example selection are defined in the supplementary material.}
  \label{fig:maps_object}
  \vspace{-2pt}
\end{figure*}

\subsection{Ablation of XSA and ESR}
\label{subsec:components}
\label{sec:mechanism}

\begin{table}[t]
  \centering
  \caption{Inference interventions without retraining. A fixed \method detector is evaluated on 3,000 test images. Drops measure reliance on the learned gates and paths.}
  \label{tab:ablation}
  \small
  \renewcommand{\arraystretch}{0.9}
  \setlength{\tabcolsep}{12pt}
  \resizebox{\linewidth}{!}{\input{sec/tables/tab_inference}}
\end{table}

\noindent\textbf{Semantic adaptation and structural refinement.}
XSA and ESR provide complementary gains, improving mAP by 2.1 and 2.8 points individually and 4.4 points together in~\cref{tab:xsa_esr}.
The combined model improves on both single-stage variants on five datasets, while XSA alone performs best on CLCXray.
The probes further show that XSA improves category prediction while largely preserving box-refinement accuracy, whereas ESR strengthens box refinement.
These results support combining semantic adaptation with explicit structural refinement.

\noindent\textbf{Spatial selectivity at inference.}
The trained detector depends on spatially aligned gates, with mean replacement and spatial shuffling reducing mAP by 10.8 and 13.7 points without retraining, as shown in~\cref{tab:ablation}.
Shuffling preserves gate values but disrupts their placement, and its larger effect at stricter IoU thresholds links gate placement to precise localization.
Disabling either re-injection path also substantially degrades performance, showing that the trained detector relies on both paths.
These interventions measure reliance on jointly learned components rather than their individual training-time contributions.

\begin{table}[t]
  \centering
  \caption{{Astra as an agentic orchestrator on 3,000 images.} \emph{Images only} allows cropping and enlargement but no detector calls.}
  \label{tab:astra_main}
  \small
  \setlength{\tabcolsep}{4pt}
  \input{sec/tables/tab_astra_main}
\end{table}

\subsection{Object Query Analysis}
\label{sec:object_query}
To understand where the localization gains come from,
we examine whether the features distinguish an object from the cluttered bag contents around it.
For the largest object in each image, we take a token inside the object as the query and compare its similarity to the rest of the object with its similarity to the surrounding bag contents.
\cref{fig:maps_object} illustrates this behavior, with responses that stay on the queried object instead of leaking into overlapping items.
After normalizing each similarity map, the query token of \method is on average 0.492 more similar to the rest of its object than to the surrounding bag contents, whereas this gap is at most 0.430 for the other six models, as detailed in the supplementary material.
This agrees with the large AP$_{75}$ gain in~\cref{tab:main} and suggests that XSA and ESR together make object extents more explicit in the features the detector relies on.

\subsection{Boosting Frontier Orchestrators via GeoRay}
\label{sec:astra_main}
A recent large-scale evaluation shows that GPT-6 Astra~\cite{gpt6astra} approaches or even exceeds specialist models on many semantic and reasoning tasks, including object detection on natural images, but still falls short when outputs must be metrically precise or depend on specialized domain knowledge~\cite{astra_vision}.
Since the same study finds that specialist models used as tools can close part of this gap, we examine whether \method can serve as such a specialist tool for X-ray detection.
On its own, Astra reaches only 29.6 mAP; with \method available as a detector API, it reaches 68.8 (\cref{tab:astra_main}), compared with 64.6 when using the \lingbot detector, which is 2.0 mAP above \method alone.
Astra's weak image-only result, especially at AP$_{75}$, indicates that precise boxes come from the detector, while the agent further refines its predictions.
Specialist X-ray detectors and agentic models are thus complementary~\cite{astra_vision}; the protocol is described in the supplementary material.

%% file: sec/tables/tab_main_refs.tex
\begin{tabular}{@{}lccc|cccccc@{}}
\toprule
Detector & AP$^{95}_{50}$ & AP$_{50}$ & AP$_{75}$ & CLCXray & DvXray & SIXray & HiXray & PIDray & PIXray \\
\midrule
LingBot                    & 61.8 & 82.3 & 67.5 & 58.4 & 61.7 & 59.6 & 45.0 & 67.6 & 78.7 \\
RT-DETR$^*$         & \underline{63.0} & 81.3 & \underline{68.9} & 58.0 & \underline{66.4} & 57.5 & \underline{48.1} & 65.0 & \textbf{83.3} \\
LIM~\cite{hixray}                & 60.1 & 81.2 & 65.7 & 58.5 & 58.6 & 58.2 & 44.5 & 65.9 & 74.9 \\
SDANet~\cite{pidray}             & 62.6 & 82.9 & 68.7 & \textbf{60.6} & 62.7 & \underline{60.6} & 45.1 & 68.1 & 78.5 \\
AO-DETR~\cite{aodetr}            & 61.4 & \underline{83.0} & 66.9 & \underline{60.2} & 60.2 & 56.5 & 44.9 & \underline{69.2} & 77.3 \\
\method                          & \textbf{66.2} & \textbf{84.2} & \textbf{73.5} & 59.1 & \textbf{68.0} & \textbf{64.6} & \textbf{50.7} & \textbf{71.9} & \underline{83.1} \\
{\color{teal}$\Delta$} vs. LingBot & \color{teal}{+4.4} & \color{teal}{+1.9} & \color{teal}{+6.0} & \color{teal}{+0.7} & \color{teal}{+6.3} & \color{teal}{+5.0} & \color{teal}{+5.7} & \color{teal}{+4.4} & \color{teal}{+4.4} \\
\bottomrule
\end{tabular}

%% file: sec/tables/tab_ablation_xsa_esr.tex
\begin{tabular}{@{}lccc|cccccc@{}}
\toprule
Detector & AP$^{95}_{50}$ & AP$_{50}$ & AP$_{75}$ & CLCXray & DvXray & SIXray & HiXray & PIDray & PIXray \\
\midrule
LingBot                         & 61.8 & 82.3 & 67.5 & 58.4 & 61.7 & 59.6 & 45.0 & 67.6 & 78.7 \\
+ XSA                           & 63.9 & 83.2 & \underline{70.8} & \textbf{60.1} & 63.8 & 62.3 & \underline{49.1} & 69.3 & 78.9 \\
+ ESR                           & \underline{64.6} & \underline{83.7} & 70.7 & 58.7 & \underline{67.2} & \underline{64.1} & 47.0 & \underline{69.4} & \underline{81.3} \\
\textbf{\method}                & \textbf{66.2} & \textbf{84.2} & \textbf{73.5} & \underline{59.1} & \textbf{68.0} & \textbf{64.6} & \textbf{50.7} & \textbf{71.9} & \textbf{83.1} \\
\bottomrule
\end{tabular}

%% file: sec/tables/tab_inference.tex
\begin{tabular}{@{}lccc|c@{}}
\toprule
\method at inference & AP$^{95}_{50}$ & AP$_{50}$ & AP$_{90}$ & $\Delta$ AP$^{95}_{50}$ \\
\midrule
Unmodified & 66.9 & 84.8 & 41.4 & ref. \\
Gates set to their mean & 56.1 & 77.1 & 26.2 & $-$10.8 \\
Gates shuffled spatially & 53.2 & 74.7 & 23.5 & $-$13.7 \\
Re-injection off & 55.5 & 75.9 & 28.0 & $-$11.4 \\
Pyramid path off & 42.7 & 64.7 & 12.5 & $-$24.2 \\
Both paths off & 20.4 & 35.4 & 3.8 & $-$46.5 \\
\bottomrule
\end{tabular}

%% file: sec/tables/tab_astra_main.tex
\begin{tabular}{@{}lccc@{}}
\toprule
Setting & AP$^{95}_{50}$ & AP$_{50}$ & AP$_{75}$ \\
\midrule
Astra, images only & 29.6 & 42.5 & 31.3 \\
\method detector & 66.8 & 84.7 & 74.4 \\
\textbf{Astra + \method detector} & \textbf{68.8} & \textbf{87.3} & \textbf{75.7} \\
\bottomrule
\end{tabular}

%% file: sec/6_Conclusion.tex
\section{Conclusion}
\label{sec:conclusion}
We have investigated geometric pretraining for X-ray prohibited item detection, finding that 2D structural priors provide the strongest localization performance among the four backbones evaluated. Building on this finding, we introduced \method, combining X-ray self-supervised adaptation with edge-guided feature re-injection. Experiments across six datasets demonstrate improved detection under both single and mixed dataset training, with fewer false alarms at matched recall. Together, these findings highlight 2D structural priors as a useful foundation for transferring large-scale RGB pretraining to X-ray detection and learning from heterogeneous supervision.

\section*{LLM Usage Statement}
Throughout the preparation of this work, we used ChatGPT to check drafts for logical inconsistencies and help write and debug our training and evaluation scripts. However, the conceptualization, problem formulation, experimental setup, and resulting claims are entirely our own. We personally ran and verified every experiment to obtain the reported numbers, and we take full responsibility for the entirety of this paper.

%% file: sec/X_suppl.tex
\appendix

\section*{Supplementary Material Overview}
This supplementary material provides the following content:
\begin{itemize}
  \item Benchmark and implementation details (\cref{sec:supp_benchmark}).
  \item Details of the backbone study (\cref{sec:supp_frozen}).
  \item Additional analysis of ESR (\cref{sec:supp_refs}).
  \item Object-query analysis and additional feature maps (\cref{sec:supp_maps}).
  \item False alarms on negative bags (\cref{sec:supp_benign}).
  \item Full results of the frontier-orchestrator evaluation (\cref{sec:supp_vlm}).
  \item Qualitative Comparison of Detections and Edge Predictions (\cref{sec:supp_vq}).
  \item Limitations (\cref{sec:supp_limits}).
\end{itemize}
Code, configurations, and split files will be released, so we describe only the settings needed to interpret the results.

\section{Benchmark and Implementation Details}
\label{sec:supp_benchmark}
\label{sec:supp_impl}

\noindent\textbf{Unified category space.}
As shown in~\cref{tab:classes}, the six datasets are mapped into a unified space of 22 categories, 17 of which are annotated by at least two datasets.
\textit{Knife} includes the ``dagger'' and ``Swiss army knife'' of CLCXray and \textit{Blade} covers the ``blade'' of CLCXray and the ``razor'' and ``saw blades'' of both DvXray and PIXray.
Similarly, the ``water'' of HiXray and the drink containers of CLCXray, such as ``plastic bottles'', are merged into \textit{Liquid container}, while the ``cosmetic'' category of HiXray is excluded.

\noindent\textbf{Data splits.}
\Cref{tab:main,tab:xsa_esr} are evaluated on all 31,914 test images listed in~\cref{tab:datasets}.
For SIXray, we take the positive images of the SIXray10 test split, and for DvXray, the two views of each bag are treated as separate images.
Checkpoints are selected on validation images that are disjoint from these test splits.
\Cref{tab:single_vs_joint} leaves out the 522 test images without boxes, 66 from DvXray and 456 from HiXray, which is why \method reaches 66.2 mAP in~\cref{tab:main} but 66.3 in~\cref{tab:single_vs_joint}.

\noindent\textbf{Dataset-aware partial supervision.}
\label{sec:dps}
Since each dataset annotates only part of the unified label space, objects from unannotated classes would be incorrectly treated as background.
Specifically, for an image $x$ from dataset $d(x)$, we compute the classification loss only over its annotated classes $\mathcal C_{d(x)}$:
\begin{equation}
  \mathcal L_{\rm cls}(x)=
  \frac{|\mathcal C|}{|\mathcal C_{d(x)}|}
  \sum_q\sum_{c\in\mathcal C_{d(x)}}
  \ell(p_{q,c},t_{q,c}),
  \label{eq:dps}
\end{equation}
where $q$ indexes queries and $\ell$ is the per-class classification loss of the detector, while the box losses remain the same.
Following federated detection~\cite{lvis,centernet2}, we apply this rule in both single-dataset and mixed training.
Dataset identity only decides which classes enter the loss and is never given to the detector as input.

\noindent\textbf{Backbones.}
The backbone study adopts DINOv2-L/14 with registers~\cite{registers}, DINOv3-L/16, the VGGT-1B aggregator, and \lingbot-L/16.
For each backbone, we build a three-level pyramid from its final-layer features, following the simple feature pyramid of ViTDet~\cite{vitdet}.
The patch-14 backbones take $518^2$ inputs, whose size is divisible by the patch size.
Note that, no backbone uses data augmentation during detection training.

\begin{table}[t]
  \centering
  \small
  \setlength{\tabcolsep}{3.5pt}
  \resizebox{\linewidth}{!}{\input{sec/tables/tab_classes}}
  \caption{Unified label space and the datasets that annotate each class.}
  \label{tab:classes}
\end{table}

\noindent\textbf{More on X-ray semantic adaptation and edge-guided structural re-injection.}
The unlabeled pool for X-ray semantic adaptation (XSA) contains the 88,021 training images in~\cref{tab:datasets} and 5,738 de-duplicated DvXray negatives, without any test image.
XSA runs for 30k updates in three stages.
The first 5k updates warm up the projection heads with the backbone frozen, and the next 20k train the backbone and heads together, both with two $256^2$ global and eight $112^2$ local crops at a batch size of 128.
The last 5k updates switch to two $512^2$ global views without local crops at a batch size of 32.
The multiplicative mixed view in~\cref{subsec:XSA} is applied with a probability of 0.2.
ESR extracts edge features with 64 channels after blocks 6, 12, 18, and 24, and re-injects them into the token stream after the first three.
Each re-injected residual is bounded to 10\% of the magnitude of the incoming tokens, so that it refines the pretrained features instead of overwriting them.
On PIDray and PIXray, the only datasets with instance masks, the predicted edges are supervised by the mask outlines with a focal loss.
For all images, the off-the-shelf edge detector SAUGE~\cite{sauge} provides soft pseudo-edge targets, which are supervised with a binary cross-entropy loss.

\noindent\textbf{Compared methods.}
The end-to-end RT-DETR-L baseline uses its official HGNetv2-L backbone initialized from COCO.
Among the modules plugged into the frozen \lingbot detector, LIM~\cite{hixray} and SDANet~\cite{pidray} operate on the feature pyramid, while AO-DETR~\cite{aodetr} changes query selection and box updates in the decoder.
Since these modules use the frozen \lingbot backbone without XSA, the like-for-like comparison is ESR on the same backbone, which reaches 64.6 mAP in~\cref{tab:mer_paths} and already exceeds all compared methods in~\cref{tab:main}.

\noindent\textbf{Computational cost.}
ESR adds 0.53M trainable parameters, 1.2 GFLOPs, and 2.4\,ms of latency to the frozen ViT-L detector, whose forward pass takes 30\,ms at $512^2$ on a single H100.
XSA only changes the backbone weights, and neither the self-distillation heads nor the edge teacher is needed at inference.

\section{Details of the Backbone Study}
\label{sec:supp_frozen}

\begin{table}[t]
  \centering
  \small
  \setlength{\tabcolsep}{4pt}
  \resizebox{\linewidth}{!}{\input{sec/tables/tab_probe_adapted}}
  \caption{Linear probes on the final-layer tokens of the mixed-training detectors.}
  \label{tab:probe_adapted}
\end{table}

This section details the analyses behind~\cref{tab:structure,fig:tokens}, which relate the localization accuracy of each detector to the priors encoded in its frozen backbone, and further extends the same probes to the adapted backbones.

\begin{table*}[t]
  \centering
  \small
  \setlength{\tabcolsep}{4pt}
  \input{sec/tables/tab_motivation_single}
  \caption{Box precision of the single-dataset detectors. \textit{next} indicates the second-best backbone.}
  \label{tab:motivation}
\end{table*}

\noindent\textbf{Localization quality.}
To find out whether the advantage of \lingbot comes from localization or recognition, we compare the box precision of the four single-dataset detectors in~\cref{tab:motivation}, where \lingbot leads at strict IoU thresholds and keeps this lead with oracle class labels.
The class oracle removes recognition errors, and the matched-box statistics use only the 36,422 objects found by all four detectors, so every backbone is evaluated on the same objects.
\lingbot reaches 34.0 AP$_{90}$, followed by VGGT with 30.6 and the DINO series with 28.4--29.2.
Meanwhile, with oracle class labels, \lingbot still leads with 61.0 mAP against at most 58.9.
On the common objects, its matched boxes have a mean IoU of 0.884, and 56.2\% of them reach an IoU of 0.9, compared with at most 52.3\% for the other backbones.
The lead also holds in both aspect-ratio groups and on the PIDray hard subset, with margins of 4.0--4.3 AP$_{90}$, so it does not come from a particular object shape or from easy images.
In contrast, with oracle boxes, where each prediction is snapped to an overlapping ground-truth box of its predicted class with IoU $\geq$ 0.1, so that localization errors are removed, DINOv2 performs best in~\cref{tab:structure}, in line with its semantics-oriented pretraining.
\textit{Hence, the advantage of \lingbot lies in box precision rather than in classification.}

\noindent\textbf{Linear probes.}
To see whether this precision is already present in the frozen tokens, we fit linear probes on each backbone, and \lingbot gives the best box-refinement IoU and object-token mask IoU in~\cref{tab:structure}b.
The probes use 3,000 test images, 500 sampled at random from each dataset, and are trained on one half of each dataset and evaluated on the other.
The box probe refines perturbed ground-truth boxes, which start at a mean IoU of 0.604, from the features around their edges, while the object-token probe predicts whether a token lies inside an annotated box.
Because the probes are linear and the backbones stay frozen, these scores reflect what the pretrained tokens already encode, instead of what a detector could learn on top of them.
\textit{This shows that the localization advantage of \lingbot already exists in its frozen representation.}

\noindent\textbf{Probes of the adapted backbones.}
To understand how XSA and ESR change the pretrained representation, we apply the same probes and an additional category probe to the final-layer tokens of the mixed-training detectors.
As shown in~\cref{tab:probe_adapted}, XSA mainly enhances category information, raising category accuracy from 0.736 to 0.843 while keeping box-refinement IoU at the level of the frozen backbone, \ie, 0.707 against 0.702.
In contrast, ESR improves both box-refinement IoU and category accuracy, which suggests that clearer object extents make the box features easier to classify.
Furthermore, when \method combines the two, it achieves the best results on both probes.
\textit{XSA and ESR thus strengthen the representation of \lingbot in complementary ways, consistent with the component analysis in~\cref{subsec:components}.}

\noindent\textbf{Geometric embedding.}
In~\cref{tab:structure}c, we measure boundary information in three ways, where \lingbot leads on all of them.
The boundary query places nine points on object outlines in 100 PIDray and 100 PIXray test images and measures the discrimination between outlines tokens of objects from the background by cosine similarity.
The edge AUROC applies the object-token probe only to tokens next to box edges, and the attention measure is the share of the last-layer deformable-attention~\cite{deformabledetr} weight within one token of the box edge in the mixed-training detectors, computed over 1,031 objects in 600 test images.
\lingbot outperforms VGGT by 0.022 AUROC on the boundary query, and this ranking holds after subtracting the per-image mean token.
Meanwhile, the detector built on \lingbot places 60.1\% of the attention weight near box edges, against 51.6--56.2\% for the other backbones.
\textit{These results indicate that \lingbot encodes object boundaries within its pretrained tokens, and that the detector built on it attends more to these boundaries.}

\begin{figure*}[t]
  \centering
  \includegraphics[width=\textwidth]{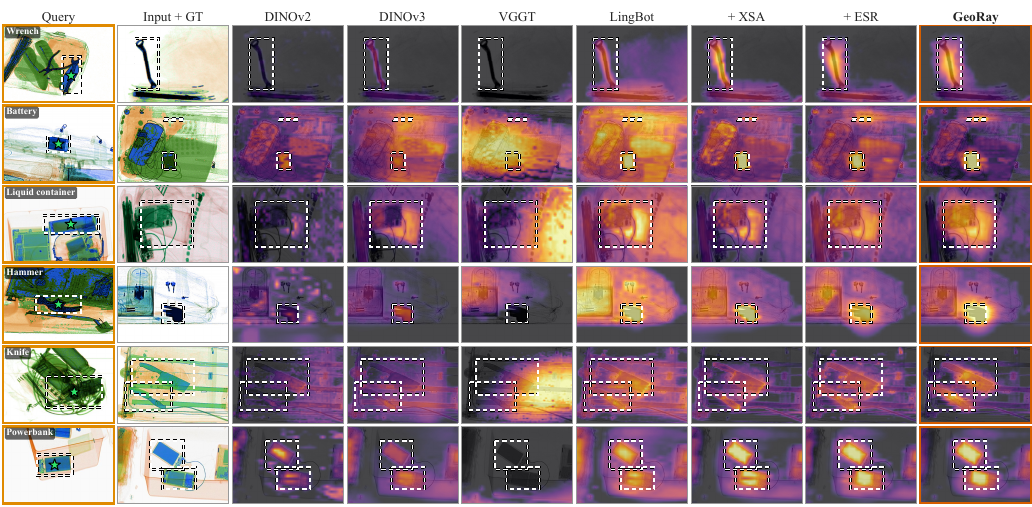}
  \caption{Cross-dataset queries. The star marks the query token at the center of a same-class box from another dataset, and the class name is shown on each query image.}
  \label{fig:maps_cross}
\end{figure*}

\noindent\textbf{Cross-dataset similarity.}
To test whether these structural cues are shared across scanners, we match objects from the same class across datasets, where \lingbot gives the highest AUROC and inside-minus-outside similarity in~\cref{tab:structure}d.
Following~\cite{amir2021,dift}, each object in one dataset is paired with an image of the same class from another dataset, giving 2,969 pairs over the 17 shared classes.
The mean centered token inside the source box serves as the query, and no correspondence model is trained.
Examples in~\cref{fig:maps_cross} show the same trend, with responses that follow the target object across scanners and pseudo-color mappings.
\textit{This suggests that the structural representation of \lingbot supports correspondence across datasets without relying on scanner-specific appearance.}

\noindent\textbf{Feature energy.}
\Cref{fig:tokens} visualizes the channel-wise $L_2$ norm of the finest feature map at the detection-head input, excluding positions affected by padding.
Each map is normalized on its own, so colors are comparable only within a map.

\section{Additional Analysis of ESR}
\label{sec:supp_refs}

This section extends the ablations in~\cref{subsec:components} by examining where the edge features should be re-injected and whether the gain of ESR is due to additional parameters. It then analyzes how much the trained detector relies on the gates and where they respond.

\begin{table}[t]
  \centering
  \small
  \setlength{\tabcolsep}{3pt}
  \resizebox{\linewidth}{!}{\input{sec/tables/tab_mer_paths}}
  \caption{Ablation of ESR under mixed training. Re-inj.\ denotes the blocks after which edge features are re-injected, and all ESR variants keep the pyramid path. Adapters match ESR in parameters and depths but have no edge branch.}
  \label{tab:mer_paths}
\end{table}

\noindent\textbf{Re-injection paths.}
To determine where the edge features should be re-injected, we compare ESR variants with different paths in~\cref{tab:mer_paths}, and re-injection into the backbone yields the most significant improvement.
With the pyramid path alone, mAP improves only from 61.8 to 62.2, whereas adding re-injection after blocks 6, 12, and 18 increases it to 64.6.
Re-injection at a single depth yields smaller gains, reaching 63.0 after block 6 and 62.7 after block 18.
\textit{The gain of ESR is therefore mainly attributed to its role in guiding the subsequent backbone computation at multiple depths.}

\begin{figure*}[t]
  \centering
  \includegraphics[width=\textwidth]{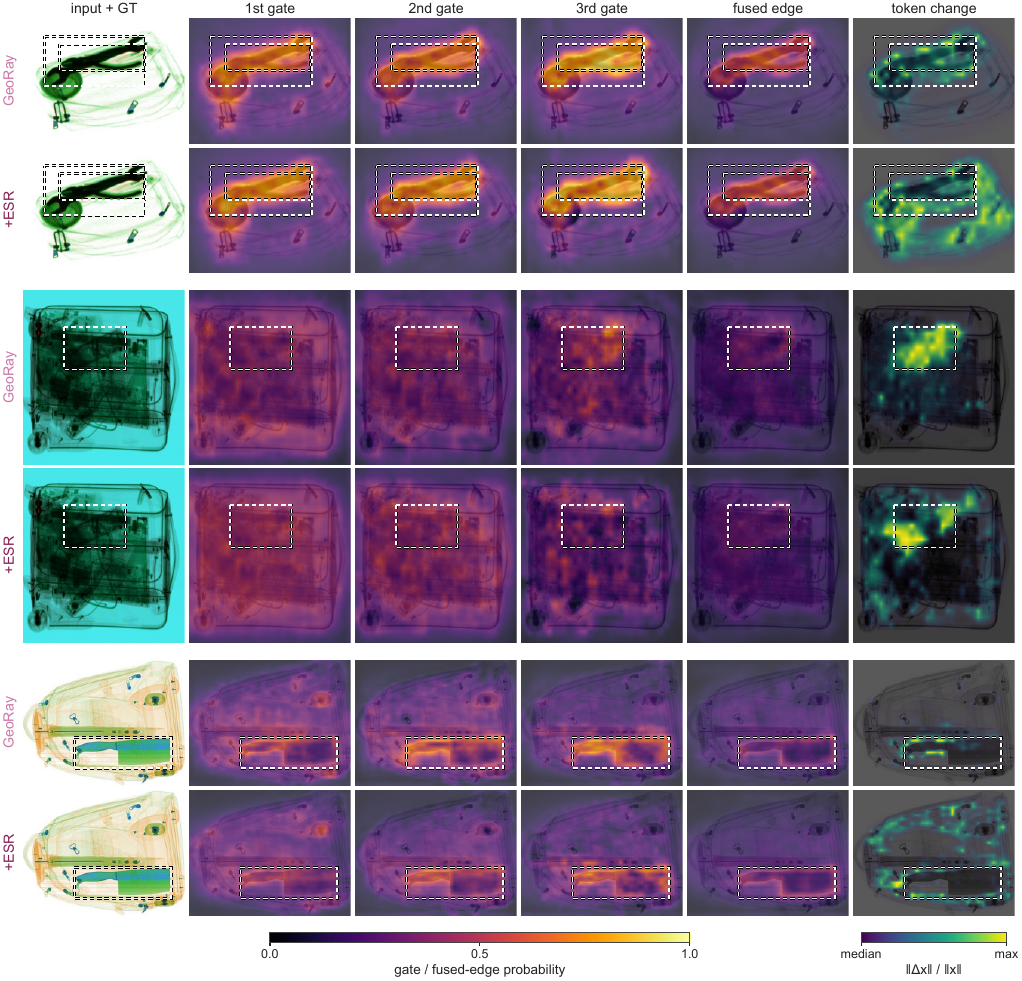}
  \caption{Gates and token changes of \method in the upper row of each pair and of ESR on the original backbone in the lower row: the three local gates in order of depth, the fused edge probability, and the relative change of final-layer tokens, shown from the per-image median upward.}
  \label{fig:mechanism_full}
\end{figure*}

\noindent\textbf{Parameter-matched adapters.}
To separate the effect of the edge branch from that of additional parameters, we insert generic adapters with the same 0.53M parameters at the same depths, implemented either as a token MLP or as a depthwise convolution on the token grid, but without the edge branch.
These adapters improve the frozen backbone by 1.5--1.6 mAP, whereas ESR improves it by 2.8, and the same trend holds on the XSA backbone, where the token MLP reaches 64.4 and \method reaches 66.2.
\textit{Additional capacity alone therefore does not explain the gain of ESR.}

\noindent\textbf{Inference interventions.}
The interventions in~\cref{tab:ablation} modify a trained \method detector without retraining and are evaluated on the same 3,000 images used for the linear probes, on which the unmodified detector reaches 66.9 mAP.
Mean replacement sets each gate to its mean value, spatial shuffling permutes gate values across positions, and disabling a path sets its residual to zero.
\textit{The resulting drops measure how much the trained detector relies on each component, whereas~\cref{tab:mer_paths} measures the benefit of training with it.}

\noindent\textbf{Gate responses.}
The fused gate of \method separates positions inside ground-truth boxes from the background with an AUROC of 0.95 on 100 test images randomly sampled from each dataset.
As shown in~\cref{fig:mechanism_full}, the gates concentrate on the objects, while the token change of \method stays closer to them than that of ESR alone.
\textit{This spatial selectivity agrees with the large drops in~\cref{tab:ablation} when the gates are replaced by their mean or shuffled across positions.}

\begin{table}[t]
  \centering
  \caption{False-alarm rates in percent on negative images. R80/R85/R90 use dataset-specific recall levels, and Full-test R85 uses one threshold for 85\% recall over all six test splits.}
  \label{tab:benign}
  \small
  \setlength{\tabcolsep}{3pt}
  \resizebox{\linewidth}{!}{\input{sec/tables/tab_benign}}
\end{table}

\begin{figure*}[t]
  \centering
  \includegraphics[width=\textwidth]{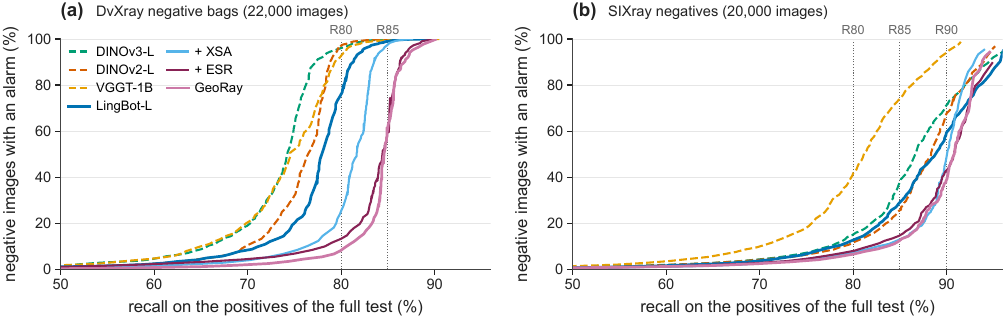}
  \caption{Fraction of negative images with at least one alarm as the threshold varies. Dotted lines mark the operating points in~\cref{tab:benign}.}
  \label{fig:benign_curves}
\end{figure*}

\section{Object Queries and Feature Maps}
\label{sec:supp_maps}

This section defines the object-query analysis in~\cref{sec:object_query} and provides more feature maps of the same seven detectors.

\noindent\textbf{Models, images, and selection.}
\Cref{fig:maps_object,fig:maps_cross} compare the seven mixed-training detectors of~\cref{tab:single_vs_joint,tab:xsa_esr} on a fixed sample of 1,600 test images, with 400 images each from PIDray and PIXray and 200 from each of the other four datasets.
All query maps use final-layer tokens, which already include the preceding re-injections for ESR and \method.
The displayed rows are selected examples, whereas the reported scores summarize all images.

\noindent\textbf{Object queries.}
To check whether the features separate an object from the overlapping bag contents, we query each image with a token inside its largest object, and~\cref{fig:maps_object} shows that \method gives the highest object-to-context contrast.
Note that, we utilize the token of the largest annotated object that lies farthest from its boundary as the query.
The score is the difference in normalized similarity between the queried object and the background bag contents, excluding the query and its neighbors.
Specifically, object tokens are assigned by instance masks for PIDray and PIXray and by boxes elsewhere.
The query token of \method is 0.492 more similar to the rest of its object than to the surrounding bag contents, against at most 0.430 for the other six models.
Because box-assigned object tokens may include some background, this score measures feature contrast instead of segmentation accuracy.
\textit{XSA and ESR thus make object extents stand out more clearly from the surrounding clutter.}

\noindent\textbf{Cross-dataset queries.}
To see whether adaptation also improves correspondence across datasets, we query each image with a token from a same-class object in another dataset, and~\cref{fig:maps_cross} shows that the contrast grows with each component.
Specifically, the query is the token at the center of a same-class box from another dataset, which gives 1,383 query pairs in the sample.
The score is the mean centered similarity inside target-class boxes minus that at bag-content locations outside all boxes.
The contrast increases from 0.108 for \lingbot to 0.120 with XSA, 0.155 with ESR, and 0.173 for \method.
Note that, unlike the box-level evaluation in~\cref{tab:structure}d, which uses the mean centered token inside the source box, this analysis uses a single token at the box center, so the two sets of scores are not directly comparable.
Both analyses nevertheless agree that \lingbot already leads among the frozen backbones.
\textit{XSA and ESR therefore further strengthen the cross-dataset correspondence that \lingbot inherits from pretraining.}

\section{False Alarms on Negative Bags}
\label{sec:supp_benign}

Most screened bags contain no prohibited items, so we also measure how often each detector raises a false alarm on negative images.

\begin{table}[t]
  \centering
  \small
  \setlength{\tabcolsep}{3pt}
  \resizebox{\linewidth}{!}{\input{sec/tables/tab_astra_all}}
  \caption{GPT-6 Astra alone and with each detector as a tool, on 3,000 test images.}
  \label{tab:astra}
\end{table}

\noindent\textbf{Protocol.}
An image triggers an alarm if any prediction exceeds a threshold, which is set for each detector to reach a given recall at an IoU of 0.5 on the positive test images.
We use 22,000 DvXray negatives, counting both views of each bag, and an evenly spaced sample of 20,000 SIXray negatives.
Since DvXray recall saturates near 90\%, its operating points stop at 85\%.

\noindent\textbf{Results.}
As shown in~\cref{tab:benign}, \method reduces false alarms on both negative sets, lowering the alarm rate of frozen \lingbot on DvXray from 76.6\% to 8.3\% at 80\% recall and giving the lowest rate at every SIXray operating point.
The reduction is similar on the DvXray negatives that also appear in the unlabeled XSA pool and on the remaining ones, which suggests that the improvement does not come from these shared images.
Both detectors reach a similar maximum recall on DvXray, but \method assigns higher scores to true positives and therefore reaches the same recall at a much higher threshold, as the curves in~\cref{fig:benign_curves} show.
At 85\% recall on DvXray, however, all detectors still alarm on most negatives, so high-recall screening remains difficult.
\textit{The gains of \method thus extend beyond tighter boxes to fewer false alarms on bags without prohibited items.}

\section{Frontier Orchestrator Evaluation}
\label{sec:supp_vlm}
\label{sec:vlm}

This section gives the protocol and full results of the evaluation in~\cref{sec:astra_main}.

\noindent\textbf{Protocol.}
We sample 500 test images per dataset, anonymize their filenames, and give GPT-6 Astra~\cite{gpt6astra,astra_vision} the images and the 22 class names, without the dataset identity.
Astra decides on its own how to inspect each image and returns scored boxes, and in the tool setting it may additionally call one detector as it sees fit.
All settings are scored on the same 3,000 images with the benchmark evaluator.
\Cref{tab:astra} also reports each detector alone on this subset, which differs from the one used for the linear probes, and \method reaches 66.8 mAP on it.

\noindent\textbf{Results.}
To examine how the orchestrator and the detector tools complement each other, we extend~\cref{tab:astra_main} to all detector tools and datasets in~\cref{tab:astra}.
On its own, Astra reaches only 29.6 mAP and degrades sharply at strict IoU thresholds, \eg, from 52.9 AP$_{50}$ to 15.7 AP$_{75}$ on SIXray, showing that it cannot localize objects precisely from the images alone.
Every detector tool substantially improves on this result, and with \method as its tool, Astra reaches 68.8 mAP, the highest score in~\cref{tab:astra}.
Although Astra adds 2.6 mAP to \lingbot and 2.0 to \method, \method alone still outperforms every combination of Astra with another detector.
\textit{Precise boxes thus come mainly from the specialist detector, and the orchestrator can refine them further.}

\section{Qualitative Comparison of Detections and Edge Predictions}
\label{sec:supp_vq}

\begin{figure*}[t]
  \centering
  \includegraphics[width=\textwidth]{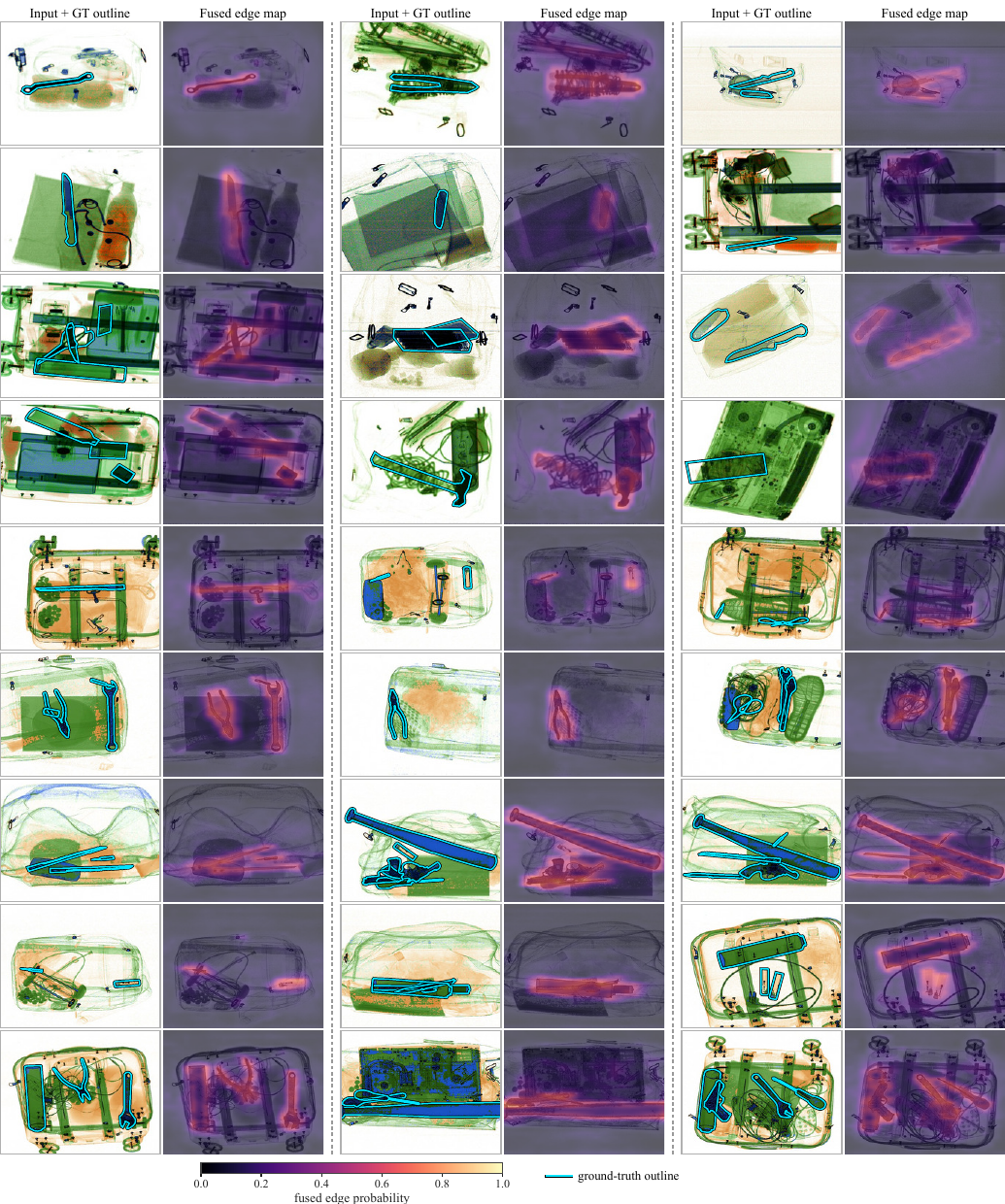}
  \caption{Fused edge probability of \method on PIDray and PIXray test images. Each pair shows the input with ground-truth outlines in cyan and the edge probability overlaid on the grayscale input.}
  \label{fig:edge_pred}
\end{figure*}

\noindent\textbf{Edge predictions.}
\Cref{fig:edge_pred} shows the fused edge probability of \method, predicted at $128^2$ for a $512^2$ input, on PIDray and PIXray test images.
The response follows the annotated objects and their shapes, most clearly for knives, wrenches, and saw blades, while the surrounding bag contents respond weakly.
It also covers object interiors rather than only thin contours, and the $128^2$ resolution blurs fine structures.
\textit{The edge branch therefore marks object extents more than precise outlines, in line with the gate responses above.}

\begin{figure*}[p]
  \centering
  \includegraphics[width=\textwidth]{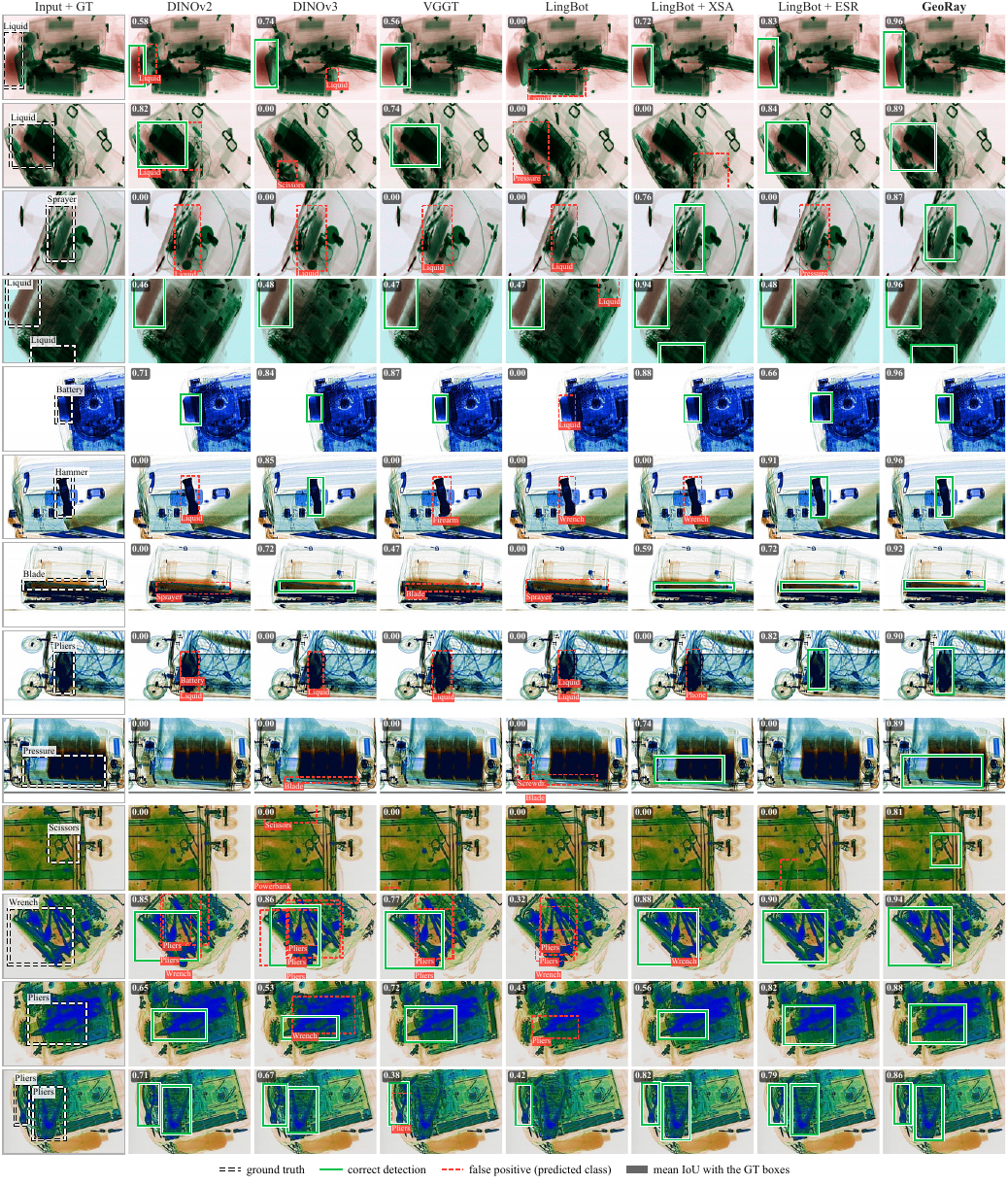}
  \caption{Additional detections on CLCXray, DvXray, and SIXray. Boxes are drawn as in~\cref{fig:comparison}, and the number in each cell is the mean IoU of the best same-class detection for each ground-truth box.}
  \label{fig:detections_a}
\end{figure*}

\begin{figure*}[p]
  \centering
  \includegraphics[width=\textwidth]{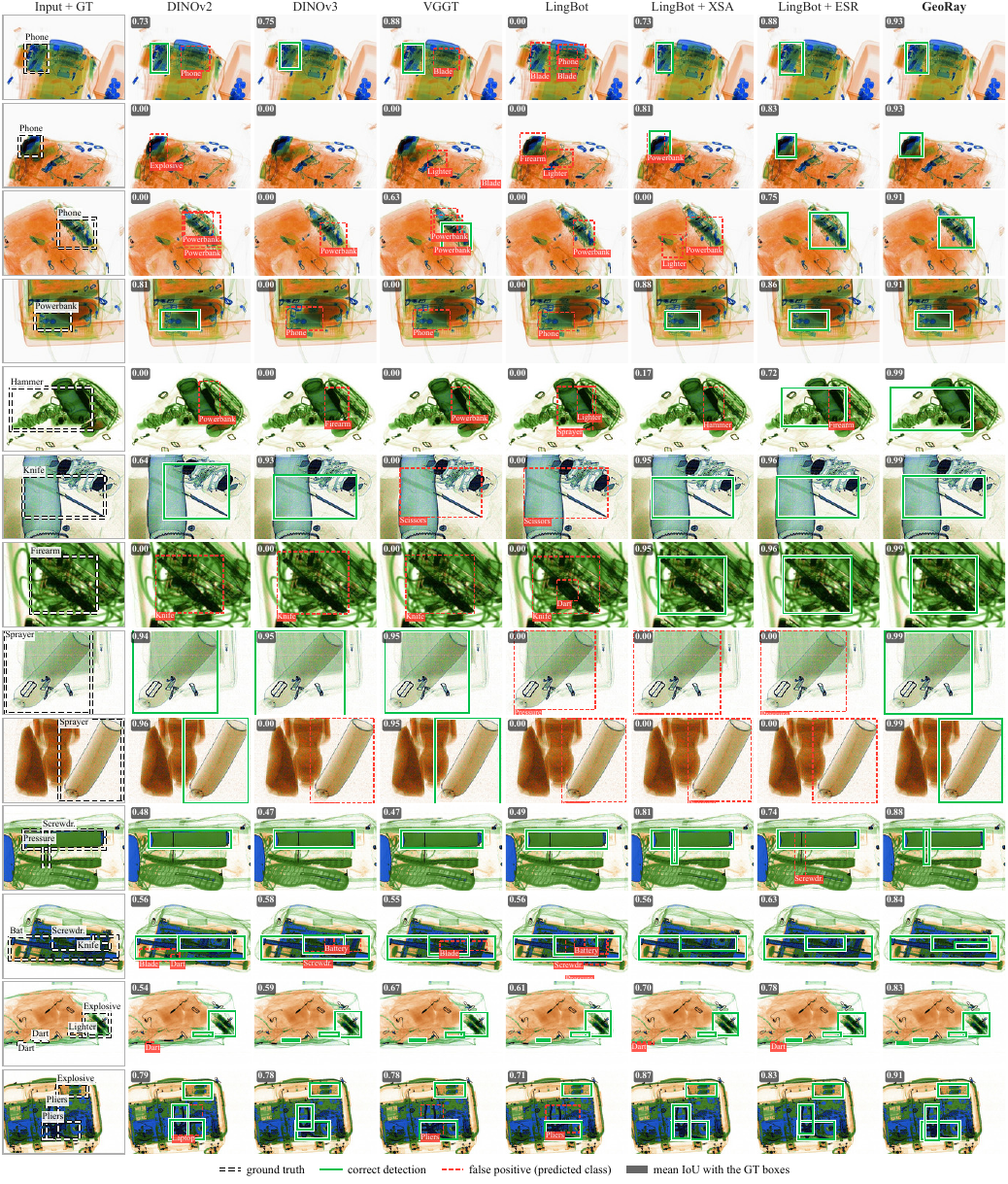}
  \caption{Additional detections on HiXray, PIDray, and PIXray, drawn as in~\cref{fig:detections_a}.}
  \label{fig:detections_b}
\end{figure*}

\noindent\textbf{Detections.}
\Cref{fig:detections_a,fig:detections_b} present additional bounding-box predictions of the seven mixed-training detectors.
The DINO backbones usually recognize the prohibited items but place loose or shifted boxes, consistent with their weaker box precision in~\cref{tab:motivation}.
VGGT places tighter boxes than the DINO backbones, in line with its higher AP$_{90}$, but still misses several objects.
The frozen \lingbot detector localizes best among the four backbones, yet it misses or misclassifies at least one object in most of the selected examples.
Adding XSA or ESR recovers most of these objects, but their boxes remain looser than those of \method.
In contrast, \method detects every object in these images and gives the tightest boxes, closely following the annotated extents.
\textit{These examples are consistent with the component analysis in~\cref{subsec:components}, where XSA and ESR each help and their combination gives the most precise localization.}

\section{Limitations}
\label{sec:supp_limits}

Although \method improves prohibited item detection with frozen foundation backbones, several limitations remain.
First, we evaluate \method extensively on six public benchmarks, but we have not deployed it in a real screening system.
These benchmarks are curated collections of scans and cannot represent the full variability of real deployments, such as different scanner models, imaging settings, packing habits, and site-specific lists of prohibited items, nor do they measure how operators act on the alarms.
Consequently, strong benchmark performance should not be read as a guarantee of reliable operation, and any deployment requires validation on the target scanner and operating threshold.
Second, \method produces scored detections rather than final decisions, and a detection alone does not establish that a bag is dangerous.
\method should therefore serve as a decision-support tool for human operators rather than as an autonomous decision-maker.
Finally, this work focuses on two-dimensional X-ray images, and each view is processed independently.
Some threats may require additional information to be detected reliably, such as raw dual-energy signals, the correspondence between multiple views, or volumetric CT.
Extending \method to such inputs is an important direction for future work.

%% file: sec/tables/tab_classes.tex
\begin{tabular}{@{}lcccccc|c@{}}
\toprule
Class & CLC & DvX & SIX & HiX & PID & PIX & datasets \\
\midrule
Firearm &  & \checkmark & \checkmark &  & \checkmark & \checkmark & 4 \\
Bullet &  &  &  &  & \checkmark &  & 1 \\
Explosive &  & \checkmark &  &  &  & \checkmark & 2 \\
Knife & \checkmark & \checkmark & \checkmark &  & \checkmark & \checkmark & 5 \\
Blade & \checkmark & \checkmark &  &  &  & \checkmark & 3 \\
Scissors & \checkmark & \checkmark & \checkmark &  & \checkmark & \checkmark & 5 \\
Hammer &  & \checkmark &  &  & \checkmark & \checkmark & 3 \\
Wrench &  & \checkmark & \checkmark &  & \checkmark & \checkmark & 4 \\
Pliers &  & \checkmark & \checkmark &  & \checkmark & \checkmark & 4 \\
Screwdriver &  & \checkmark &  &  &  & \checkmark & 2 \\
Bat &  & \checkmark &  &  & \checkmark & \checkmark & 3 \\
Handcuffs &  &  &  &  & \checkmark &  & 1 \\
Dart &  & \checkmark &  &  &  & \checkmark & 2 \\
Lighter &  & \checkmark &  & \checkmark & \checkmark & \checkmark & 4 \\
Battery &  & \checkmark &  &  &  & \checkmark & 2 \\
Powerbank &  &  &  & \checkmark & \checkmark &  & 2 \\
Phone &  &  &  & \checkmark &  &  & 1 \\
Laptop &  &  &  & \checkmark &  &  & 1 \\
Tablet &  &  &  & \checkmark &  &  & 1 \\
Liquid container & \checkmark &  &  & \checkmark &  &  & 2 \\
Sprayer & \checkmark &  &  &  & \checkmark &  & 2 \\
Pressure &  & \checkmark &  &  &  & \checkmark & 2 \\
\midrule
classes per dataset & 5 & 14 & 5 & 6 & 12 & 14 & 22 \\
\bottomrule
\end{tabular}

%% file: sec/tables/tab_probe_adapted.tex
\begin{tabular}{@{}lcc@{}}
\toprule
Final-layer tokens & Category accuracy & Box refinement IoU \\
\midrule
\lingbot & 0.736 & 0.702 \\
\lingbot + XSA & 0.843 & 0.707 \\
\lingbot + ESR & 0.859 & 0.738 \\
\textbf{\method} (XSA + ESR) & \textbf{0.899} & \textbf{0.741} \\
\bottomrule
\end{tabular}

%% file: sec/tables/tab_motivation_single.tex
\begin{tabular}{@{}lcccc|c@{}}
\toprule
 & DINOv3-L/16 & DINOv2-L/14 & VGGT-1B & LingBot-L/16 & LingBot $-$ next \\
\midrule
\multicolumn{6}{@{}l}{\emph{Detection, full test (31,914 images)}} \\
mAP$_{90}$ & 29.2 & 28.4 & 30.6 & \textbf{34.0} & +3.4 \\
mAP, class oracle & 58.4 & 58.9 & 57.4 & \textbf{61.0} & +2.0 \\
\midrule
\multicolumn{6}{@{}l}{\emph{The 36,422 objects all four detectors find}} \\
mean IoU of the matched box & 0.871 & 0.871 & 0.876 & \textbf{0.884} & +0.008  \\
share boxed at IoU $\ge 0.9$ (\%) & 49.4 & 49.1 & 52.3 & \textbf{56.2} & +3.8  \\
\midrule
\multicolumn{6}{@{}l}{\emph{All objects of the full test}} \\
recall at IoU 0.9, all objects (\%) & 36.4 & 36.1 & 37.8 & \textbf{41.5} & +3.7  \\
AP$_{90}$, aspect ratio $<1.5$ & 33.9 & 33.7 & 33.7 & \textbf{37.9} & +4.0 \\
AP$_{90}$, aspect ratio 1.5--2.5 & 31.8 & 30.6 & 32.8 & \textbf{36.9} & +4.1  \\
AP$_{90}$, PIDray \emph{hard} subset & 39.3 & 37.1 & 38.1 & \textbf{43.6} & +4.3 \\
\bottomrule
\end{tabular}

%% file: sec/tables/tab_mer_paths.tex
\begin{tabular}{@{}lccccc@{}}
\toprule
Variant & Re-inj. & Params & mAP & AP$_{50}$ & AP$_{75}$ \\
\midrule
\multicolumn{6}{@{}l}{\emph{Frozen LingBot-L/16 backbone}} \\
Frozen backbone & & 0 & 61.8 & 82.3 & 67.5 \\
Adapter, token MLP & & 0.53M & 63.4 & 82.9 & 69.8 \\
Adapter, depthwise $3{\times}3$ & & 0.53M & 63.3 & 83.4 & 69.3 \\
\cmidrule(l){1-6}
ESR, pyramid path only & -- & 0.33M & 62.2 & 81.7 & 68.4 \\
ESR & 6 & 0.40M & 63.0 & 82.7 & 69.0 \\
ESR & 18 & 0.40M & 62.7 & 82.1 & 69.0 \\
ESR (Ours) & 6, 12, 18 & 0.53M & 64.6 & 83.7 & 70.7 \\
\midrule
\multicolumn{6}{@{}l}{\emph{XSA backbone}} \\
XSA backbone & & 0 & 63.9 & 83.2 & 70.8 \\
Adapter, token MLP & & 0.53M & 64.4 & 83.5 & 71.1 \\
\textbf{\method} (Ours) & 6, 12, 18 & 0.53M & 66.2 & 84.2 & 73.5 \\
\bottomrule
\end{tabular}

%% file: sec/tables/tab_benign.tex
\begin{tabular}{@{}lcc|ccc|cc@{}}
\toprule
 & \multicolumn{2}{c|}{DvXray benign} & \multicolumn{3}{c|}{SIXray negatives} & \multicolumn{2}{c}{full-test recall 85\%} \\
Backbone / adaptation & R80 & R85 & R80 & R85 & R90 & DvX & SIX \\
\midrule
DINOv3-L/16 & 96.3 & 99.9 & 15.1 & 37.9 & 71.0 & 36.8 & 36.4 \\
DINOv2-L/14 & 97.3 & 99.9 & 11.5 & 25.7 & 67.9 & 32.0 & 24.6 \\
VGGT-1B & 92.9 & 99.5 & 41.5 & 74.2 & 94.1 & 76.5 & 57.9 \\
LingBot-L/16 & 76.6 & 99.0 & 12.9 & 29.1 & 59.4 & 33.6 & 27.1 \\
\midrule
LingBot + XSA & 24.9 & 97.6 & 7.1 & 13.2 & 49.3 & 22.4 & 12.3 \\
LingBot + ESR & 13.3 & \textbf{59.5} & 8.0 & 15.0 & 43.1 & 21.3 & 13.6 \\
\textbf{\method} (XSA + ESR) & \textbf{8.3} & 62.4 & \textbf{6.6} & \textbf{12.7} & \textbf{39.0} & \textbf{11.5} & \textbf{10.6} \\
\bottomrule
\end{tabular}

%% file: sec/tables/tab_astra_all.tex
\begin{tabular}{@{}lc|cccccc@{}}
\toprule
Model & Avg. & CLCXray & DvXray & SIXray & HiXray & PIDray & PIXray \\
\midrule
\multicolumn{8}{@{}l}{\textit{mAP}} \\
Astra alone (images only) & 29.6 & 29.4 & 21.5 & 23.0 & 39.5 & 30.7 & 33.3 \\
LingBot-L/16 detector & 62.0 & 59.8 & 61.9 & 62.4 & 44.5 & 64.3 & 78.9 \\
\quad + Astra & 64.6 & 61.7 & 65.6 & 62.3 & 47.6 & 68.3 & 81.9 \\
VGGT-1B detector & 60.6 & 58.0 & 63.5 & 55.1 & 45.0 & 63.7 & 78.1 \\
\quad + Astra & 60.4 & 58.2 & 63.6 & 51.4 & 45.8 & 64.9 & 78.7 \\
DINOv2-L/14 detector & 58.8 & 58.6 & 55.9 & 55.3 & 45.4 & 66.2 & 71.4 \\
\quad + Astra & 59.9 & 59.2 & 57.7 & 55.0 & 47.0 & 67.6 & 73.1 \\
DINOv3-L/16 detector & 58.1 & 57.8 & 54.7 & 56.8 & 45.0 & 62.5 & 71.9 \\
\quad + Astra & 59.0 & 58.3 & 56.2 & 55.2 & 46.6 & 64.4 & 73.1 \\
\method & 66.8 & 60.6 & 68.9 & \textbf{64.0} & \textbf{50.8} & 72.7 & 84.1 \\
\quad + Astra & \textbf{68.8} & \textbf{63.9} & \textbf{72.3} & 63.3 & \textbf{50.8} & \textbf{76.5} & \textbf{86.3} \\
\midrule
\multicolumn{8}{@{}l}{\textit{AP$_{50}$}} \\
Astra alone (images only) & 42.5 & 36.8 & 25.5 & 52.9 & 60.2 & 36.9 & 43.0 \\
LingBot-L/16 detector & 81.7 & 72.7 & 81.4 & 88.1 & 75.4 & 78.3 & 94.4 \\
\quad + Astra & 84.6 & 74.7 & 86.1 & 89.2 & 78.6 & 82.8 & 96.1 \\
VGGT-1B detector & 80.5 & 72.3 & 81.8 & 80.7 & 76.9 & 78.8 & 92.7 \\
\quad + Astra & 80.5 & 73.1 & 81.9 & 77.5 & 77.4 & 79.5 & 93.8 \\
DINOv2-L/14 detector & 81.9 & 75.3 & 80.0 & 84.2 & 79.3 & 81.4 & 91.2 \\
\quad + Astra & 83.2 & 75.8 & 81.6 & 84.3 & 81.1 & 83.1 & 93.1 \\
DINOv3-L/16 detector & 80.8 & 73.5 & 76.5 & 86.3 & 77.4 & 78.5 & 92.7 \\
\quad + Astra & 81.6 & 73.8 & 78.4 & 85.0 & 78.5 & 80.7 & 93.3 \\
\method  & 84.7 & 71.9 & 86.8 & 89.1 & 78.4 & 85.2 & 96.5 \\
\quad + Astra & 87.3 & 77.5 & 90.0 & 89.9 & 80.5 & 88.0 & 97.8 \\
\midrule
\multicolumn{8}{@{}l}{\textit{AP$_{75}$}} \\
Astra alone (images only) & 31.3 & 31.6 & 23.6 & 15.7 & 44.7 & 33.5 & 38.4 \\
LingBot-L/16 detector & 67.4 & 66.1 & 66.9 & 69.4 & 47.0 & 69.4 & 85.8 \\
\quad + Astra & 70.8 & 69.8 & 70.0 & 71.1 & 50.0 & 75.0 & 89.2 \\
VGGT-1B detector & 65.8 & 66.0 & 67.0 & 61.8 & 46.4 & 68.9 & 84.9 \\
\quad + Astra & 65.6 & 64.7 & 68.3 & 57.4 & 47.1 & 70.8 & 85.5 \\
DINOv2-L/14 detector & 64.4 & 64.6 & 61.4 & 61.8 & 46.8 & 72.7 & 79.3 \\
\quad + Astra & 65.7 & 64.7 & 62.7 & 62.6 & 48.4 & 74.0 & 81.5 \\
DINOv3-L/16 detector & 63.1 & 64.1 & 60.9 & 62.8 & 45.7 & 67.1 & 78.2 \\
\quad + Astra & 64.1 & 65.4 & 61.3 & 62.2 & 46.4 & 69.8 & 79.8 \\
\method  & 74.4 & 69.6 & 75.5 & 71.1 & 61.1 & 77.3 & 91.6 \\
\quad + Astra & 75.7 & 71.9 & 77.5 & 71.1 & 57.3 & 82.9 & 93.4 \\
\bottomrule
\end{tabular}

%% file: main.bib
@article{lingbotvision2026,
  title={Vision Pretraining for Dense Spatial Perception},
  author={Fu, Zelin and Tan, Bin and Sun, Changjiang and Liu, Shaohui and Zheng, Kecheng and Xu, Yinghao and Zhu, Xing and Shen, Yujun and Xue, Nan},
  journal={arXiv:2607.05247},
  year={2026}
}

@article{dinov2,
  title   = {{DINOv2}: Learning Robust Visual Features without Supervision},
  author  = {Oquab, Maxime and Darcet, Timoth{\'e}e and Moutakanni, Th{\'e}o and Vo, Huy V. and Szafraniec, Marc and Khalidov, Vasil and Fernandez, Pierre and Haziza, Daniel and Massa, Francisco and El-Nouby, Alaaeldin and Assran, Mido and Ballas, Nicolas and Galuba, Wojciech and Howes, Russell and Huang, Po-Yao and Li, Shang-Wen and Misra, Ishan and Rabbat, Michael and Sharma, Vasu and Synnaeve, Gabriel and Xu, Hu and J{\'e}gou, Herv{\'e} and Mairal, Julien and Labatut, Patrick and Joulin, Armand and Bojanowski, Piotr},
  journal = {TMLR},
  year    = {2024}
}

@article{dinov3,
  title={Dinov3},
  author={Sim{\'e}oni, Oriane and Vo, Huy V and Seitzer, Maximilian and Baldassarre, Federico and Oquab, Maxime and Jose, Cijo and Khalidov, Vasil and Szafraniec, Marc and Yi, Seungeun and Ramamonjisoa, Micha{\"e}l and others},
  journal={arXiv:2508.10104},
  year={2025}
}

@inproceedings{vggt,
  title={Vggt: Visual geometry grounded transformer},
  author={Wang, Jianyuan and Chen, Minghao and Karaev, Nikita and Vedaldi, Andrea and Rupprecht, Christian and Novotny, David},
  booktitle={CVPR},
  year={2025}
}

@inproceedings{rtdetr,
  title={Detrs beat yolos on real-time object detection},
  author={Zhao, Yian and Lv, Wenyu and Xu, Shangliang and Wei, Jinman and Wang, Guanzhong and Dang, Qingqing and Liu, Yi and Chen, Jie},
  booktitle={CVPR},
  year={2024}
}

@inproceedings{deformabledetr,
  title     = {Deformable detr: Deformable transformers for end-to-end object detection},
  author    = {Zhu, Xizhou and Su, Weijie and Lu, Lewei and Li, Bin and Wang, Xiaogang and Dai, Jifeng},
  booktitle = {ICLR},
  year      = {2021}
}

@inproceedings{sauge,
  title={Sauge: Taming sam for uncertainty-aligned multi-granularity edge detection},
  author={Liufu, Xing and Tan, Chaolei and Lin, Xiaotong and Qi, Yonggang and Li, Jinxuan and Hu, Jian-Fang},
  booktitle={AAAI},
  year={2025}
}

@inproceedings{sixray,
  title={Sixray: A large-scale security inspection x-ray benchmark for prohibited item discovery in overlapping images},
  author={Miao, Caijing and Xie, Lingxi and Wan, Fang and Su, Chi and Liu, Hongye and Jiao, Jianbin and Ye, Qixiang},
  booktitle={CVPR},
  year={2019}
}

@inproceedings{opixray,
  title={Occluded prohibited items detection: An x-ray security inspection benchmark and de-occlusion attention module},
  author={Wei, Yanlu and Tao, Renshuai and Wu, Zhangjie and Ma, Yuqing and Zhang, Libo and Liu, Xianglong},
  booktitle={ACMMM},
  year={2020}
}

@inproceedings{hixray,
  title={Towards real-world X-ray security inspection: A high-quality benchmark and lateral inhibition module for prohibited items detection},
  author={Tao, Renshuai and Wei, Yanlu and Jiang, Xiangjian and Li, Hainan and Qin, Haotong and Wang, Jiakai and Ma, Yuqing and Zhang, Libo and Liu, Xianglong},
  booktitle={ICCV},
  year={2021}
}

@inproceedings{pidray,
  title={Towards real-world prohibited item detection: A large-scale x-ray benchmark},
  author={Wang, Boying and Zhang, Libo and Wen, Longyin and Liu, Xianglong and Wu, Yanjun},
  booktitle={ICCV},
  year={2021}
}

@article{clcxray,
  title={Detecting overlapped objects in X-ray security imagery by a label-aware mechanism},
  author={Zhao, Cairong and Zhu, Liang and Dou, Shuguang and Deng, Weihong and Wang, Liang},
  journal={TIFS},
  year={2022}
}

@article{dvxray,
  title={Toward dual-view X-ray baggage inspection: A large-scale benchmark and adaptive hierarchical cross refinement for prohibited item discovery},
  author={Ma, Bowen and Jia, Tong and Li, Mingyuan and Wu, Songsheng and Wang, Hao and Chen, Dongyue},
  journal={TIFS},
  year={2024}
}

@article{pixray,
  title={Automated segmentation of prohibited items in X-ray baggage images using dense de-overlap attention snake},
  author={Ma, Bowen and Jia, Tong and Su, Min and Jia, Xiaodong and Chen, Dongyue and Zhang, Yichun},
  journal={TMM},
  year={2022}
}

@article{akcay2022survey,
  title={Towards automatic threat detection: A survey of advances of deep learning within X-ray security imaging},
  author={Akcay, Samet and Breckon, Toby},
  journal={PR},
  year={2022}
}

@article{aodetr,
  title={Ao-detr: Anti-overlapping detr for x-ray prohibited items detection},
  author={Li, Mingyuan and Jia, Tong and Wang, Hao and Ma, Bowen and Lu, Hui and Lin, Shuyang and Cai, Da and Chen, Dongyue},
  journal={TNNLS},
  year={2024}
}

@inproceedings{registers,
  title={Vision transformers need registers},
  author={Darcet, Timoth{\'e}e and Oquab, Maxime and Mairal, Julien and Bojanowski, Piotr},
  booktitle={ICLR},
  year={2024}
}

@inproceedings{dino,
  title={Emerging properties in self-supervised vision transformers},
  author={Caron, Mathilde and Touvron, Hugo and Misra, Ishan and J{\'e}gou, Herv{\'e} and Mairal, Julien and Bojanowski, Piotr and Joulin, Armand},
  booktitle={ICCV},
  year={2021},
}

@inproceedings{ibot,
  title={ibot: Image bert pre-training with online tokenizer},
  author={Zhou, Jinghao and Wei, Chen and Wang, Huiyu and Shen, Wei and Xie, Cihang and Yuille, Alan and Kong, Tao},
  booktitle={ICLR},
  year={2022}
}

@inproceedings{coco,
  title={Microsoft coco: Common objects in context},
  author={Lin, Tsung-Yi and Maire, Michael and Belongie, Serge and Hays, James and Perona, Pietro and Ramanan, Deva and Doll{\'a}r, Piotr and Zitnick, C Lawrence},
  booktitle={ECCV},
  year={2014}
}

@inproceedings{vitdet,
  title={Exploring plain vision transformer backbones for object detection},
  author={Li, Yanghao and Mao, Hanzi and Girshick, Ross and He, Kaiming},
  booktitle={ECCV},
  year={2022}
}

@misc{gpt6astra,
  title        = {{GPT-6 Astra}: model documentation},
  author       = {{OpenAI}},
  year         = {2026},
  howpublished = {\url{https://developers.openai.com/api/docs/models/gpt-6-astra}},
  note         = {Accessed October 2026}
}

@inproceedings{gatedscnn,
  title={Gated-scnn: Gated shape cnns for semantic segmentation},
  author={Takikawa, Towaki and Acuna, David and Jampani, Varun and Fidler, Sanja},
  booktitle={ICCV},
  year={2019}
}

@inproceedings{amir2021,
  title     = {Deep {ViT} Features as Dense Visual Descriptors},
  author    = {Amir, Shir and Gandelsman, Yossi and Bagon, Shai and Dekel, Tali},
  booktitle = {ECCV workshop},
  year      = {2022}
}

@article{dmlnet,
  title={Dual-mode learning for multi-dataset X-ray security image detection},
  author={Yang, Fenghong and Jiang, Runqing and Yan, Yan and Xue, Jing-Hao and Wang, Biao and Wang, Hanzi},
  journal={TIFS},
  year={2024}
}

@inproceedings{lvis,
  title={Lvis: A dataset for large vocabulary instance segmentation},
  author={Gupta, Agrim and Dollar, Piotr and Girshick, Ross},
  booktitle={CVPR},
  year={2019}
}

@article{centernet2,
  title={Probabilistic two-stage detection},
  author={Zhou, Xingyi and Koltun, Vladlen and Kr{\"a}henb{\"u}hl, Philipp},
  journal={arXiv:2103.07461},
  year={2021}
}

@article{zhang2026pdsxray,
  title={PDSXray: A benchmark dataset for pseudocoloring-driven domain adaptation in security X-ray inspection},
  author={Zhang, Xiaohao and Qiao, Jiansen and Wang, Xianyu and Zhang, Wenjie and Li, Jianxun and Shi, Yinxue},
  journal={Scientific Data},
  year={2026},
  publisher={Nature Publishing Group UK, London}
}

@article{dift,
  title={Emergent correspondence from image diffusion},
  author={Tang, Luming and Jia, Menglin and Wang, Qianqian and Phoo, Cheng Perng and Hariharan, Bharath},
  journal={NeurIPS},
  year={2023}
}

@inproceedings{sablayrolles2019koleo,
  author       = {Alexandre Sablayrolles and
                  Matthijs Douze and
                  Cordelia Schmid and
                  Herv{\'{e}} J{\'{e}}gou},
  title        = {Spreading vectors for similarity search},
  booktitle    = {{ICLR}},
  year         = {2019}
}

@article{astra_vision,
  title={Hard Vision, Easy Vision: What GPT-6 Astra Reveals Across Computer Vision},
  author={Rasheed, Hanoona and Kurpath, Mohammed Irfan and Ren, Bin and Cholakkal, Hisham and Khan, Fahad Shahbaz and Khan, Salman},
  journal={arXiv:2609.35718},
  year={2026}
}

@article{cani2026comparative,
  title={Illicit object detection in x-ray imaging using deep learning techniques: A comparative evaluation},
  author={Cani, Jorgen and Diou, Christos and Evangelatos, Spyridon and Argyriou, Vasileios and Radoglou-Grammatikis, Panagiotis and Sarigiannidis, Panagiotis and Varlamis, Iraklis and Papadopoulos, Georgios Th},
  journal={IEEE Access},
  year={2026}
}

@inproceedings{depthart2026,
  title     = {{DepthART}: Scaling Foundation Monocular Depth to Tiny Models},
  author    = {Xue, Feng and Chen, Wu and Zhao, Mingshuai and Zhong, Guofeng and Ming, Anlong and Wang, Haozhe and Lei, Dianqiao and Lin, Zhaowen and Zhang, Haiyang and Sebe, Nicu},
  booktitle = {ACMMM},
  year      = {2026}
}

@article{Li2026MuScV2,
  title   = {{MuSc-V2}: Zero-Shot Multimodal Industrial Anomaly Classification and Segmentation with Mutual Scoring of Unlabeled Samples},
  author  = {Li, Xurui and Xue, Feng and Zhou, Yu},
  journal = {TPAMI},
  year    = {2026}
}

@inproceedings{yang2024vidar,
  title     = {Visual Point Cloud Forecasting Enables Scalable Autonomous Driving},
  author    = {Yang, Zetong and Chen, Li and Sun, Yanan and Li, Hongyang},
  booktitle = {CVPR},
  year      = {2024}
}

@inproceedings{yang2024depthanything,
  title     = {Depth Anything: Unleashing the Power of Large-Scale Unlabeled Data},
  author    = {Yang, Lihe and Kang, Bingyi and Huang, Zilong and Xu, Xiaogang and Feng, Jiashi and Zhao, Hengshuang},
  booktitle = {CVPR},
  year      = {2024},
}

@inproceedings{liu2024groundingdino,
  title     = {{Grounding DINO}: Marrying {DINO} with Grounded Pre-Training for Open-Set Object Detection},
  author    = {Liu, Shilong and Zeng, Zhaoyang and Ren, Tianhe and Li, Feng and Zhang, Hao and Yang, Jie and Jiang, Qing and Li, Chunyuan and Yang, Jianwei and Su, Hang and Zhu, Jun and Zhang, Lei},
  booktitle = {ECCV},
  year      = {2024}
}

@inproceedings{radford2021clip,
  title     = {Learning Transferable Visual Models from Natural Language Supervision},
  author    = {Radford, Alec and Kim, Jong Wook and Hallacy, Chris and Ramesh, Aditya and Goh, Gabriel and Agarwal, Sandhini and Sastry, Girish and Askell, Amanda and Mishkin, Pamela and Clark, Jack and Krueger, Gretchen and Sutskever, Ilya},
  booktitle = {ICML},
  year      = {2021},
}

@inproceedings{he2022mae,
  title     = {Masked Autoencoders Are Scalable Vision Learners},
  author    = {He, Kaiming and Chen, Xinlei and Xie, Saining and Li, Yanghao and Doll{\'a}r, Piotr and Girshick, Ross},
  booktitle = {CVPR},
  year      = {2022},
}
